%% file: paper.tex
\documentclass{neuvi_research}
\usepackage[T1]{fontenc}
\usepackage{lmodern}
\usepackage{multirow}
\usepackage{soul}
\usepackage{pifont}

\usepackage{graphicx}
\usepackage{amsmath,amssymb}

\usepackage{makecell}
\usepackage[dvipsnames]{xcolor}
\usepackage{color, colortbl}
\usepackage{caption}
\usepackage{algorithm}
\usepackage{tikz}
\usetikzlibrary{arrows.meta,positioning,fit}

\input{preamble}

\usepackage{newtxtext}

\usepackage{algpseudocode}
\definecolor{catgray}{gray}{0.92}
\definecolor{directblue}{HTML}{1F5F8B}
\definecolor{directtint}{HTML}{EAF2F8}
\definecolor{mutedgray}{HTML}{6B7280}
\hypersetup{linkcolor=directblue, citecolor=directblue, urlcolor=directblue}

\newcommand{\ours}{\textcolor{directblue}{\textbf{DIRECT}}}

\title{Direct Text-Driven Humanoid Control as Motion Diffusion}

\author[1]{Zichong Meng}
\author[1]{Zeyu Han}
\author[1,2]{Huaizu Jiang}

\affiliation{\small $^1$Khoury College of Computer Sciences, $^2$Institute for Experiential Robotics, Northeastern University}

\abstract{
\input{sections/abstract}
}

\date{December 13th, 2026}

\DeclareRobustCommand{\lablogo}{%
  \hfill\smash{\includegraphics[width=32mm]{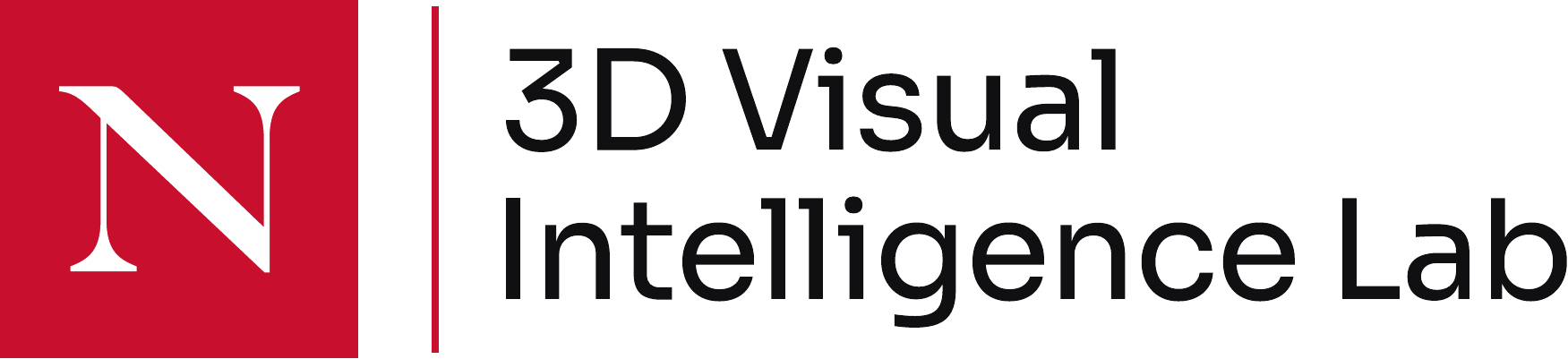}}}
\neuvidata[Project Page]{%
  \href{https://neu-3dvi.github.io/DIRECT/}{\textbf{neu-3dvi.github.io/DIRECT/}}\lablogo}

\begin{document}
\maketitle
\begin{figure}[h!]
 \centering
  \includegraphics[width=\textwidth]{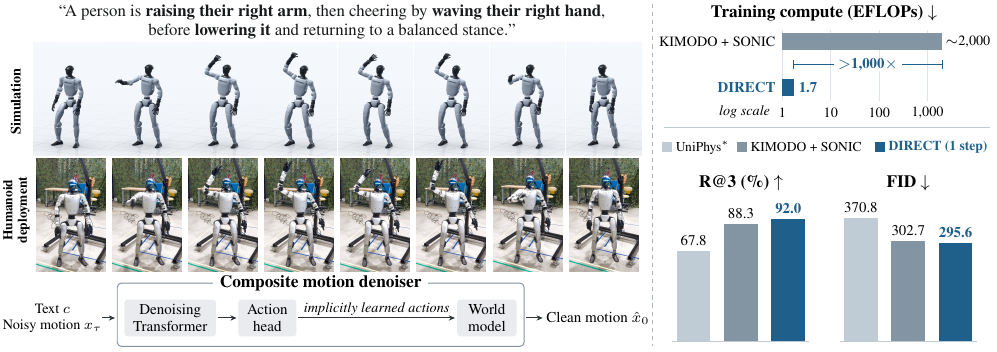}
\caption{
\textbf{\ours{}: direct text-driven humanoid control trained in motion space as an $x_0$-prediction motion diffusion model.}
\textbf{Left:} Our composite motion denoiser learns closed-loop actions implicitly without a separate tracking policy and deploys zero-shot from simulation to a real Unitree G1.
\textbf{Right:} On BONES-SEED, one-step \ours{} cuts training compute by over $1{,}000\times$ relative to KIMODO + SONIC while outperforming retrained UniPhys$^*$ (state--action) and KIMODO + SONIC in R-Precision Top-3 (R@3) and FID under the held-out full-data evaluator.
}
    \label{fig:teaser}
\end{figure}
\input{sections/1_introduction}
\input{sections/2_relatedwork}
\input{sections/3_method}
\input{sections/4_experiments}
\input{sections/5_conclusion}

\clearpage
\newpage
\bibliographystyle{assets/plainnat}
\bibliography{paper}

\end{document}

%% file: preamble.tex
\usepackage{xspace}
\makeatletter
\DeclareRobustCommand\onedot{\futurelet\@let@token\@onedot}
\def\@onedot{\ifx\@let@token.\else.\null\fi\xspace}

\makeatother

\soulregister\cite7
\soulregister\citep7
\soulregister\citet7
\soulregister\ref7
\soulregister\Cref7
\soulregister\ours0
\soulregister\textbf1
\soulregister\emph1

%% file: sections/abstract.tex
Text-driven humanoid control either pairs a kinematic motion generator with a separate tracking policy or trains a direct policy in action space.
Both paradigms still rely on a separately trained tracking policy: indirect pipelines require one at inference, while direct action-space policies require one as a teacher to collect action demonstrations.
As a result, indirect pipelines are costly to train and suffer semantic degradation when kinematic plans cannot be faithfully tracked, while direct policies imitate teacher actions, which guarantees neither physical stability nor text alignment.
In this paper, we eliminate the separate tracking policy with \ours{}, training a direct text-driven humanoid controller in motion space as a motion diffusion model.
Combining a denoising Transformer, a closed-loop proprioceptive action head, and a SuperMimic-style differentiable world model into one composite denoiser allows closed-loop actions to be learned implicitly without tracking teachers or action demonstrations.
Operating in motion space further unlocks training and post-training in a pretrained motion representation space: frozen text-to-motion retrieval (TMR) perceptual and text-alignment supervision accelerates convergence by $3\times$ in motion quality (FID) and over $5\times$ in text alignment, while extending Representation Distribution Matching (RDM) to the motion domain for the first time enables teacher-free post-training for direct one-step generation from text.
In practice, \ours{} replaces costly two-stage stacks and teacher-dependent action imitation with a single motion-space training pipeline, cutting training compute by over 1,000$\times$ relative to two-stage pipelines while supporting both fast generation and zero-shot tracking.
On BONES-SEED, one-step \ours{} substantially outperforms the action-space baseline UniPhys and surpasses KIMODO + SONIC across train-only (156.6 vs.\ 205.4 FID; 72.7\% vs.\ 58.5\% whole-set R@3) and held-out evaluators (92.0\% vs.\ 88.3\% full-data and 87.3\% vs.\ 86.2\% test-only R@3).
\ours{} also deploys zero-shot on a real Unitree G1 and extends to the physics-based SOMA character, while the base model at zero noise achieves 99.3\% zero-shot tracking success with lower local pose error than SONIC (21.0 vs.\ 28.7~mm MPJPE).

%% file: sections/1_introduction.tex
\section{Introduction}
\label{sec:introduction}

Text-driven humanoid control has emerged as an important research area, allowing users to specify diverse whole-body behaviors, such as locomotion, expressive gestures, and athletic movements, through everyday language. Unlike kinematic text-to-motion generation~\cite{tevet2023mdm,zhang2022motiondiffuse,chen2023mld,zhang2023t2mgpt,jiang2023motiongpt,guo2024momask,pinyoanuntapong2024mmm,meng2025mardm,meng2025acmdm,rempe2026kimodo,zhao2026ardy}, a humanoid robot cannot execute a motion simply by setting joint angles. It must maintain balance and realize the intended behavior through closed-loop physical control under gravity, contact, and actuation constraints.

Most existing methods follow two main paradigms.
Indirect \emph{generation-then-tracking} pipelines~\cite{ren2023insactor,tevet2025closd,xie2026textop,rempe2026kimodo,luo2025sonic} generate kinematic motion plans from text and execute them with a separately trained tracking policy.
To avoid using a tracking policy at inference time, direct control methods train a single policy in action space, spanning latent-action~\cite{tessler2024maskedmimic,shao2025langwbc,li2025roboghost,li2026mind}, raw-action~\cite{truong2024pdp,wang2025sentinel,wu2026adapt,han2026lyric}, and joint state--action~\cite{wu2025uniphys,zhang2026script,ye2026predactor} formulations.
Despite their differences, both paradigms still rely on a separately trained tracking policy, either to execute kinematic plans at inference or as a teacher to collect action demonstrations.
As a result, indirect pipelines incur heavy training compute and suffer semantic degradation when physically ungrounded plans cannot be faithfully tracked~\cite{wu2025uniphys,cho2026safeflow,kang2026semphys}.
Meanwhile, direct policies learn via teacher imitation, where action-space supervision neither guarantees stable physical states~\cite{truong2024pdp,zhang2026script,wu2026adapt} nor aligns naturally with high-level language semantics~\cite{li2025roboghost,li2026mind,zhang2026script}.

In this paper, we introduce \ours{}, which eliminates the separate tracking policy altogether by training a direct text-driven humanoid controller in motion space as a motion diffusion model.
Specifically, we build a composite motion denoiser that predicts a clean motion $x_0$ from its noisy version $x_\tau$ at noise level $\tau$, given text $c$.
It consists of three modules: a denoising Transformer~\cite{dosovitskiy2021vit} that maps $x_\tau$ and $c$ to per-frame features; a closed-loop proprioceptive action head that maps those features and humanoid observations to actions; and a differentiable world model~\cite{supermimic2026} that executes those actions into a physically realized motion $\hat{x}_0$.
Viewed end-to-end, this composite network acts as an $x_0$-prediction denoiser, shifting direct control training from action space to motion space.
To train this composite denoiser, we adopt the alternating scheme of SuperMimic~\cite{supermimic2026}, fitting the world model to simulator transitions and optimizing the denoiser through the frozen world model.
Because gradients flow from $\hat{x}_0$ back through it, closed-loop actions are learned implicitly without tracking teachers or action demonstrations.
Naturally, conditioning on a clean reference motion at zero noise ($\tau = 0$) reduces the denoiser to a tracking policy, allowing the exact same weights to perform both text-driven control and zero-shot motion tracking.

Operating in motion space further allows us to train and post-train the controller directly in a pretrained motion representation space.
During base training, alongside raw motion-space supervision, we supervise $\hat{x}_0$ with perceptual and contrastive text-alignment losses from a frozen text-to-motion retrieval (TMR) encoder~\cite{petrovich2023tmr}, optimizing closed-loop actions directly in a motion representation space and accelerating convergence by $3\times$ in motion quality (FID) and over $5\times$ in text alignment.
At inference, however, multi-step denoising would require rolling out the world model at every step, whereas naive one-step prediction suffers from mode averaging.
To resolve this within the same motion representation space, we extend Representation Distribution Matching (RDM)~\cite{feng2026rdm,meng2026virdm} to the motion domain for the first time, enabling teacher-free post-training for direct one-step generation from text in just 1k iterations.
With direct one-step generation from text, the world model can be removed completely at deployment: the denoising Transformer runs once per motion window, while the lightweight proprioceptive action head executes closed-loop control at 50~Hz.

Combining these choices, \ours{} replaces costly two-stage generation-then-tracking stacks and teacher-dependent action imitation with a single motion-space training pipeline, which achieves direct one-step generation from text, stronger motion quality and text alignment, and zero-shot tracking within one framework.
On BONES-SEED~\cite{bones2026seed} with Unitree G1, one-step \ours{} substantially outperforms the retrained action-space baseline UniPhys~\cite{wu2025uniphys} and surpasses KIMODO + SONIC~\cite{rempe2026kimodo,luo2025sonic}.
Crucially, these gains over KIMODO + SONIC hold under held-out evaluators unseen during training, reaching \textbf{92.0\%} vs.\ 88.3\% R@3 (\textbf{295.6} vs.\ 302.7 FID) on the full-data evaluator and \textbf{87.3\%} vs.\ 86.2\% R@3 on the test-only evaluator, alongside strong gains on the train-only evaluator (\textbf{156.6} vs.\ 205.4 FID; \textbf{72.7\%} vs.\ 58.5\% whole-set R@3) and comparable physical plausibility.
\ours{} trains a single composite denoiser instead of a kinematic generator and a separate RL-trained tracker, so its complete run takes only 50k base and 1k post-training iterations on a single GPU, using roughly \textbf{1/1200} of KIMODO + SONIC's training compute.
Evaluated at zero noise without any fine-tuning, the base \ours{} model achieves \textbf{99.3\%} zero-shot tracking success with lower local pose error than SONIC (\textbf{21.0} vs.\ 28.7~mm MPJPE).
Finally, we deploy our one-step, purely proprioceptive policy zero-shot on a real Unitree G1 humanoid, and show that the same formulation extends naturally to the physics-based SOMA character.

\begingroup
\makeatletter\@beginparpenalty=10000\makeatother
Our main contributions are threefold:
\begin{itemize}
  \item We propose \ours{}, a direct text-driven humanoid control framework that shifts policy training from action space to motion space by combining a denoising Transformer, a closed-loop proprioceptive action head, and a SuperMimic-style differentiable world model into one $x_0$-prediction motion diffusion model. Closed-loop actions are learned implicitly without tracking teachers or action demonstrations, unifying text-driven control and reference tracking within the same weights.
  \item Operating in motion space enables training and post-training a physical controller directly in a pretrained motion representation space. Frozen TMR perceptual and text-alignment supervision accelerates base training by $3\times$ in FID and over $5\times$ in text alignment, and extending Representation Distribution Matching (RDM) to the motion domain enables teacher-free post-training for direct one-step generation from text in 1k iterations, removing the world model completely at deployment.
  \item Trained on a single GPU, one-step \ours{} outperforms two-stage KIMODO + SONIC and action-space UniPhys on BONES-SEED across held-out evaluators, deploys zero-shot to a real Unitree G1 humanoid, and extends naturally to the physics-based SOMA character. Evaluated at zero noise without fine-tuning, the base denoiser further surpasses SONIC in local pose tracking accuracy.
\end{itemize}
\endgroup

%% file: sections/2_relatedwork.tex
\section{Related Work}
\label{sec:relatedwork}

\noindent\textbf{Kinematic Motion Generation and Tracking.}
Text-driven kinematic motion generation has been widely studied via diffusion, autoregressive, and masked generative models~\cite{tevet2023mdm,zhang2022motiondiffuse,chen2023mld,zhang2023t2mgpt,jiang2023motiongpt,guo2024momask,pinyoanuntapong2024mmm,meng2025mardm,meng2025acmdm}.
Recent methods such as KIMODO~\cite{rempe2026kimodo} and ARDY~\cite{zhao2026ardy} further improve spatial controllability and interactive streaming.
However, these models only synthesize kinematic pose trajectories rather than executable motor commands; therefore, running them on a physical humanoid requires a low-level tracking controller.
Physics-based motion tracking has progressed from single-clip imitation and motion priors~\cite{peng2018deepmimic,peng2021amp,he2025asap} to general whole-body trackers, universal motion representations, and behavioral foundation models~\cite{luo2023phc,luo2024pulse,he2024omnih2o,ji2024exbody2,he2024hover,chen2025gmt,zhang2025any2track,liao2025beyondmimic,luo2025sonic,li2025bfmzero,chen2026holomotion,supermimic2026}.
A dominant paradigm for text-driven physical control couples a kinematic motion generator with a low-level tracking policy, either open-loop or with closed-loop state feedback~\cite{ren2023insactor,tevet2025closd,xie2026textop,jia2026echo,huang2026omg,chen2026reactivebfm,rempe2026kimodo,luo2025sonic}. To narrow the gap between generated plans and physical execution, execution-aware approaches add inference-time physics projection, safety gating, or controller-aware verification~\cite{yuan2023physdiff,cho2026safeflow,cao2026texedo}, or fine-tune the kinematic generator with tracking rewards and preference optimization~\cite{serifi2024robotmdm,zhang2026physmodpo}.
Even with enhanced execution feedback, these methods still depend on training and maintaining a separate tracking policy. In contrast, \ours{} removes the separate tracking policy and trains a single closed-loop text-driven controller directly in motion space as an $x_0$-prediction motion diffusion model.

\noindent\textbf{Direct Text-Driven Control in Action Spaces.}
To avoid a separate tracker during inference, direct text-driven control approaches train a single policy to output control commands across three variants of action space: latent action, raw action, and joint state--action spaces.
Latent-action methods learn compact motor skill priors~\cite{peng2022ase,tessler2023calm,luo2024pulse} or distill RL tracking experts into language-conditioned and latent-guided policies~\cite{juravsky2023padl,juravsky2024superpadl,tessler2024maskedmimic,shao2025langwbc,li2025roboghost,li2026mind}.
Raw action-space methods adapt Diffusion Policy~\cite{chi2023diffusionpolicy} to legged and humanoid control by diffusing or flow-matching joint commands via behavior cloning on tracking expert rollouts~\cite{huang2024diffuseloco,truong2024pdp,wang2025sentinel,wu2026adapt,han2026lyric}, often adding residual RL, noise-space optimization, or on-policy RL post-tuning to preserve balance and instruction following~\cite{wang2025sentinel,wu2026adapt,han2026lyric}.
Joint state--action diffusion policies~\cite{huang2025diffusecloc,wu2025uniphys,liao2025beyondmimic,carroll2026scdp,zhang2026script,ye2026predactor,huang2026onesteer} co-predict future states alongside actions for look-ahead guidance, rolling onboard inference, or reference tracking.
Within this line, SCRIPT further applies model-free RL post-training (RLHR) to improve text alignment and stability~\cite{zhang2026script}.
Across all three action-space formulations, however, these policies still rely on separately trained tracking policy teachers to collect action demonstrations, and supervise action prediction rather than executed motion, which neither guarantees stable physical states~\cite{truong2024pdp,zhang2026script,wu2026adapt} nor aligns naturally with high-level language semantics~\cite{li2025roboghost,li2026mind,zhang2026script}.
In contrast, \ours{} shifts direct control training from action space to motion space, where closed-loop actions are learned implicitly without tracking teachers or action demonstrations.

\noindent\textbf{Differentiable Dynamics for Physics-Based Control.}
Replacing high-variance policy gradients with direct backpropagation through dynamics has substantially improved the efficiency of physics-based control, from differentiable rigid-body simulation~\cite{ren2023diffmimic,lu2026nablamimic} to learned neural world models for latent skill controllers~\cite{yao2022controlvae,yao2024moconvq} and scalable humanoid motion tracking~\cite{supermimic2026,xing2026dynamimic}.
More recently, differentiable world models have also been paired with a separate or frozen tracking controller to backpropagate execution or semantic gradients into a high-level kinematic motion generator~\cite{kang2026semphys,dong2026robomo} or a vision--language--action head~\cite{wu2026diffgroot}, while still retaining a separate low-level tracker.
In contrast, rather than training a reference tracker or fine-tuning a kinematic generator above a separate tracking policy, \ours{} incorporates a differentiable world model into a composite motion denoiser to train a direct text-driven humanoid controller directly in motion space.

\noindent\textbf{Representation-Space Supervision and One-Step Generation.}
In visual generative modeling, supervising predictions with pretrained representation encoders~\cite{johnson2016perceptual,lucas2018perceptual,yu2025repa} accelerates convergence and strengthens semantic fidelity.
In 3D kinematic motion generation, contrastive and semantic encoders such as TMR~\cite{petrovich2023tmr} similarly support motion--language alignment and perceptual supervision~\cite{tevet2022motionclip,he2025molingo,weng2025realign}. However, these techniques remain confined to kinematic generation methods.
Furthermore, matching distributions directly in frozen representation spaces enables teacher-free post-training for one-step generation across image and video domains via drifting fields~\cite{deng2026drifting}, Fr\'echet distance~\cite{yang2026fdloss}, or Representation Distribution Matching (RDM)~\cite{feng2026rdm,meng2026virdm}.
Because \ours{} operates in motion space and predicts physically realized motions, pretrained perceptual and text-alignment supervision in a motion representation space directly optimizes closed-loop humanoid control without a separate tracker.
To our knowledge, \ours{} is the first to extend RDM to the motion domain, enabling teacher-free post-training for direct one-step text-driven humanoid control.

%% file: sections/3_method.tex
\begin{figure*}[t]
    \centering
    \includegraphics[width=\linewidth]{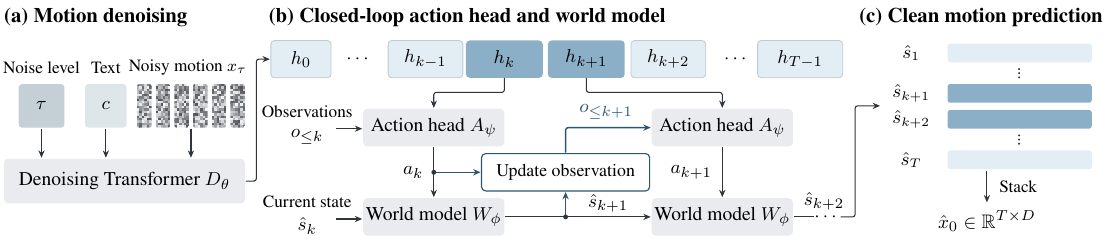}
    \caption{\textbf{Composite motion denoiser.} \ours{} composes a denoising Transformer $D_\theta$, a closed-loop action head $A_\psi$, and a differentiable world model $W_\phi$ into one composite denoiser for motion-space diffusion. \textbf{(a)} $D_\theta$ maps noisy motion $x_\tau$, noise level $\tau$, and text $c$ to per-frame denoised motion features $h_{0:T-1}$. \textbf{(b)} At each step, $A_\psi$ takes the observation history $o_{\le k}$ and feature $h_k$ to output action $a_k$, $W_\phi$ executes $a_k$ to predict the next physical state $\hat{s}_{k+1}$, and the updated observation $o_{\le k+1}$ feeds into the next step in a closed loop. \textbf{(c)} Stacking these predicted states yields the clean physical motion prediction $\hat{x}_0$. Together, these modules map noisy motion $x_\tau$ directly to clean physical motion $\hat{x}_0$, formulating direct humanoid control as an $x_0$-prediction motion diffusion model.}
    \label{fig:composite-motion-denoiser}
\end{figure*}

\section{Direct Humanoid Control in Motion Space}
\label{sec:method}

We shift direct text-driven humanoid control from action space to motion space by training the closed-loop controller as an $x_0$-prediction motion diffusion model.
We first introduce the composite motion denoiser that maps noisy motion $x_\tau$ to clean physical motion $\hat{x}_0$, learning actions implicitly without a separate tracking policy~(\Cref{sec:denoiser}).
We then describe how to train this denoiser jointly in motion space and a pretrained motion representation space~(\Cref{sec:training}).
Finally, we present teacher-free post-training via Representation Distribution Matching (RDM) for direct one-step generation from text and describe how the world model can thus be removed at deployment~(\Cref{sec:execution}).

\subsection{Composite Motion Denoiser}
\label{sec:denoiser}

Standard kinematic $x_0$-prediction motion diffusion models train a denoiser to regress clean pose trajectories directly from noisy motion and text, which cannot drive a physical humanoid without a separate tracker.
Our key idea is to absorb closed-loop control and differentiable physical dynamics into the denoiser itself, constructing a composite motion denoiser that takes a text prompt and noisy motion as input and outputs a physically realized clean-motion prediction, as shown in~\Cref{fig:composite-motion-denoiser}.
Following linear-interpolant flow matching~\cite{lipman2023flow,liu2023flow}, we sample a noise level $\tau \in [0, 1]$ during training and corrupt a clean motion sequence $x_0 \in \mathbb{R}^{T \times D}$ with Gaussian noise:
\begin{equation}
    x_\tau = (1-\tau)x_0 + \tau\epsilon,
    \qquad \epsilon \sim \mathcal{N}(0, I),
    \label{eq:motion-noise-path}
\end{equation}
where $\tau \in [0, 1]$ indexes the diffusion noise level from clean motion ($\tau = 0$) to pure Gaussian noise ($\tau = 1$).

\noindent\textbf{Motion representation.}
\label{sec:motion-representation}
We represent each motion sequence $x_0 \in \mathbb{R}^{T \times D}$ at 50~Hz by concatenating root position ($\mathbb{R}^3$), 6D root rotation ($\mathbb{R}^6$)~\cite{zhou2019continuity}, root linear and angular velocities ($\mathbb{R}^3$ each), and actuated joint positions and velocities ($\mathbb{R}^{n_q}$ each) along the channel dimension, giving $D = 3 + 6 + 3 + 3 + 2n_q = 15 + 2n_q$.
Horizontal root position and root rotation are expressed in the heading frame of the initial state, root height is absolute, and root linear and angular velocities are expressed in the local root frame, making the representation invariant to initial global position and heading.

\noindent\textbf{Denoising Transformer $D_\theta$.}
The denoising backbone $D_\theta$ is a bidirectional Transformer encoder~\cite{dosovitskiy2021vit} that maps noisy motion $x_\tau$, noise level $\tau$, and text conditioning $c$ to per-frame motion features for the action head.
Each normalized motion frame in $x_\tau$ is linearly projected into a $d$-dimensional token and added with sinusoidal temporal positional encodings.
In parallel, the noise level $\tau$ is mapped through a sinusoidal embedding and an MLP into a noise-level token, and the text embedding of $c$ is linearly projected into a text conditioning token.
We prepend these two conditioning tokens to the $T$ motion tokens along the sequence dimension and add learned token-type embeddings to distinguish the noise, text, and motion modalities.
The resulting $T + 2$ tokens pass through bidirectional Transformer blocks with self-attention and feed-forward layers, allowing every motion frame to attend jointly to the full motion window, the noise level, and the text prompt.
After a final layer normalization, we discard the two conditioning tokens and retain the remaining $T$ motion-token outputs as denoised per-frame motion features $(h_0, \dots, h_{T-1}) = D_\theta(x_\tau, \tau, c)$ for the action head.

\begin{figure}[t]
    \centering
    \includegraphics[width=\linewidth]{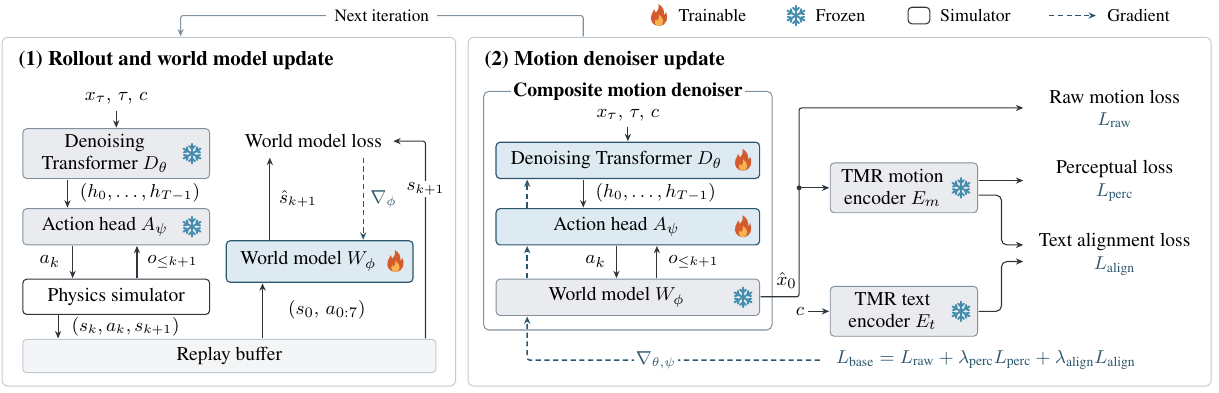}
    \caption{\textbf{Training in motion and representation space.} \textbf{(1)} We roll out the frozen controller in the physics simulator to collect transitions and train the differentiable world model $W_\phi$ to closely approximate the simulator's physical dynamics. \textbf{(2)} Freezing $W_\phi$, we train the composite motion denoiser with clean-motion prediction $\hat{x}_0$ using raw motion loss $L_{\mathrm{raw}}$, perceptual loss $L_{\mathrm{perc}}$ in representation space, and text-alignment loss $L_{\mathrm{align}}$ in representation space. Gradients backpropagate through $W_\phi$ into the action head $A_\psi$ and denoising Transformer $D_\theta$, learning closed-loop actions implicitly.}
    \label{fig:representation-supervision}
\end{figure}

\noindent\textbf{Closed-loop proprioceptive action head $A_\psi$.}
Instead of projecting $h_k$ back to the motion dimension with a linear layer as in kinematic motion diffusion models, we concatenate $h_k$ with a normalized, flattened history of proprioceptive observations $o_{\le k}$ and pass them through an MLP action head $A_\psi$ to output executable joint PD targets $a_k \in \mathbb{R}^{n_q}$ at each 50~Hz control step $k \in \{0, \dots, T-1\}$.
Each observation consists solely of proprioceptive measurements, including joint positions and velocities, body-frame angular velocity, projected gravity, and previous actions.
We exclude global root coordinates and reference-tracking error terms from the observation as they would hinder zero-shot real-robot deployment.
Conditioning each action on both $h_k$ and $o_{\le k}$ keeps control closed-loop and responsive to the robot's physical state.

\noindent\textbf{Differentiable world model $W_\phi$.}
Following SuperMimic~\cite{supermimic2026}, we approximate the non-differentiable physics simulator with an MLP-based differentiable world model $W_\phi$ that maps actions to realized motion while allowing gradients to propagate back to the controller.
Given the current physical state $\hat{s}_k$ and the action $a_k$ produced by the action head $A_\psi$, the world model $W_\phi$ predicts state increments in root pose, root velocities, and joint positions and velocities, and adds them to $\hat{s}_k$ to obtain the next state $\hat{s}_{k+1}$.
Starting from the initial state $\hat{s}_0 = s_0^{\mathrm{ref}}$, the action head $A_\psi$ and the world model $W_\phi$ roll out in a closed loop across the entire motion window.
At each step $k$, the action head $A_\psi$ produces action $a_k$ from the denoised feature $h_k$ and the current observation history $o_{\le k}$, and the world model $W_\phi$ advances the physical state to $\hat{s}_{k+1}$.
We then extract a new proprioceptive observation $o_{\le k+1}$ from the new state and performed action $(\hat{s}_{k+1}, a_k)$, which is paired with the next denoised feature $h_{k+1}$ to produce the next action $a_{k+1}$, repeating iteratively across all $T$ steps.
Collecting these predicted states across the full window yields a physically realized motion trajectory $\hat{x}_0$, which serves as the clean-motion prediction of the motion diffusion model.

\noindent\textbf{Implicitly learned actions and zero-shot tracking.}
Together, these three modules form an $x_0$-prediction motion denoiser in motion space.
Because the world model $W_\phi$ is differentiable, gradients from the clean-motion prediction $\hat{x}_0$ propagate back into both the action head $A_\psi$ and the denoising Transformer $D_\theta$, allowing closed-loop actions to be learned implicitly without a tracking policy or action demonstrations.
In addition, because diffusion training randomly samples noise levels $\tau \in [0, 1]$, conditioning the trained model on a clean reference motion at $\tau = 0$ directly turns the same model into a zero-shot tracking policy without additional fine-tuning.

\subsection{Training in Motion and Representation Space}
\label{sec:training}

As the composite motion denoiser predicts a physically realized clean motion $\hat{x}_0$ rather than direct actions, we supervise $\hat{x}_0$ in motion spaces, spanning raw motion space and a pretrained motion representation space~(\Cref{fig:representation-supervision}).

\noindent\textbf{Supervision in raw motion space ($L_{\mathrm{raw}}$).}
\label{sec:raw}
Unlike kinematic motion diffusion models that directly minimize MSE or $L_1$ error $\|\hat{x}_0 - x_0\|$, naive regression performs poorly on physical rollouts because post-fall frames dominate Euclidean error once the humanoid loses balance~(\Cref{sec:exp-raw}).
We therefore supervise the physical motion using a tracking-reward objective adapted from BeyondMimic~\cite{liao2025beyondmimic}.
At each control step $k$, we compute a step reward $r_k = \sum_j \lambda_j \exp(-e_{k,j}/\nu_j^2) - \mathrm{pen}_k$, where $e_{k,j}$ measures body position, orientation, and velocity errors together with root position and orientation errors relative to the reference motion $x_0$, and $\lambda_j, \nu_j$ control their weights and scales.
Smaller tracking errors yield higher rewards $r_k$, while $\mathrm{pen}_k$ penalizes abrupt action changes and joint-limit violations.
To discourage early falls, we introduce a differentiable soft termination probability $p_k \in [0, 1]$ that approaches $1$ whenever the robot's root height or tilt deviates excessively from the reference.
This drives the cumulative survival weight $\rho_k = \prod_{j=0}^{k-1}(1 - p_j)$, initialized at $\rho_0 = 1$, toward $0$ and suppresses all subsequent rewards.
To maximize this survival-weighted cumulative reward over a rollout segment of length $H$, we minimize its negative:
\begin{equation}
    L_{\mathrm{raw}}
    = -\mathbb{E}\!\left[\sum_{k=0}^{H-1} \gamma^k \rho_k r_k\right],
    \label{eq:raw-motion-objective}
\end{equation}
where $\gamma \in (0, 1)$ discounts future rewards within the segment.

\noindent\textbf{Supervision in motion representation space ($L_{\mathrm{perc}}, L_{\mathrm{align}}$).}
\label{sec:rep-supervision}
Similar to pixel-only supervision in visual generation~\cite{johnson2016perceptual,lucas2018perceptual}, which motivates perceptual losses, framewise supervision in raw motion space alone converges slowly and captures high-level motion semantics weakly.
Because our composite denoiser directly predicts a clean physical motion $\hat{x}_0$, we can naturally pass $\hat{x}_0$ and its text prompt $c$ through a frozen pretrained TMR motion encoder $E_m$ and text encoder $E_t$~\cite{petrovich2023tmr} to supervise the controller in a pretrained motion representation space.
Since both the frozen motion encoder $E_m$ and the world model $W_\phi$ are differentiable, gradients from this representation space flow directly back into the action head $A_\psi$ and the denoising Transformer $D_\theta$.

For perceptual supervision, we pass both the predicted motion $\hat{x}_0$ and the ground-truth motion $x_0$ through the frozen TMR~\cite{petrovich2023tmr} motion encoder $E_m$.
Across its $N$ Transformer layers, we extract the layer-$\ell$ motion-frame token features $E_\ell(\cdot)$ and the final global sequence embedding $E_f(\cdot)$.
We compare the predicted frame features $E_\ell(\hat{x}_0)$ against the ground-truth features $E_\ell(x_0)$ via normalized $L_1$ distance averaged over all $N$ layers, and compare the predicted global embedding $E_f(\hat{x}_0)$ against the ground-truth embedding $E_f(x_0)$ via cosine distance:
\begin{equation}
    L_{\mathrm{perc}}
    = \mathbb{E}\!\left[
      \frac{\lambda_{\mathrm{feat}}}{N}\sum_{\ell=1}^{N}
      \operatorname{nL1}\!\left(E_\ell(\hat{x}_0), E_\ell(x_0)\right)
      + \bigl(1 - \operatorname{cos}(E_f(\hat{x}_0), E_f(x_0))\bigr)
    \right],
    \label{eq:motion-perceptual}
\end{equation}
where $\lambda_{\mathrm{feat}}$ weights the layerwise $L_1$ term.
This supervises the predicted motion against ground truth at both the frame and whole-sequence levels in motion representation space.

For text alignment, we align each predicted global motion embedding $E_f(\hat{x}_{0,i})$ with its paired text embedding $E_t(c_i)$ across a batch of $B$ motion--text pairs using a symmetric InfoNCE loss~\cite{oord2018cpc}.
With temperature-scaled cosine similarity $\operatorname{sim}_{ij} = \operatorname{cos}(E_f(\hat{x}_{0,i}), E_t(c_j))/\eta$, the text-alignment objective is
\begin{equation}
    L_{\mathrm{align}}
    = -\frac{1}{2B}\sum_{i=1}^{B}
      \left[
      \log\frac{\exp(\operatorname{sim}_{ii})}{\sum_{j=1}^{B} \exp(\operatorname{sim}_{ij})}
      + \log\frac{\exp(\operatorname{sim}_{ii})}{\sum_{j=1}^{B} \exp(\operatorname{sim}_{ji})}
      \right].
    \label{eq:motion-text-alignment}
\end{equation}
The first term pulls each predicted motion toward its matching text prompt relative to other texts in the batch, while the second term symmetrically pulls each text prompt toward its corresponding motion.
Together, this bidirectional contrastive objective encourages the physically realized motion to faithfully reflect its text description rather than collapsing to generic movements.

\noindent\textbf{Joint objective.}
Combining supervision across raw motion space and motion representation space yields the base training objective:
\begin{equation}
    L_{\mathrm{base}}(\hat{x}_0, x_0, c)
    = L_{\mathrm{raw}}(\hat{x}_0, x_0)
    + \lambda_{\mathrm{perc}}L_{\mathrm{perc}}(\hat{x}_0, x_0)
    + \lambda_{\mathrm{align}}L_{\mathrm{align}}(\hat{x}_0, c),
    \label{eq:joint-motion-supervision}
\end{equation}
where $\lambda_{\mathrm{perc}}$ and $\lambda_{\mathrm{align}}$ balance the loss terms in motion representation space.

\noindent\textbf{Alternating training loop.}
Following SuperMimic~\cite{supermimic2026}, we adopt an alternating training loop.
Each iteration performs two updates: fitting the world model $W_\phi$ to simulator transitions and optimizing the denoising Transformer $D_\theta$ and action head $A_\psi$ through the frozen differentiable world model.
For the world-model update, we collect parallel simulator rollouts under the current controller into a replay buffer and train the world model $W_\phi$ to recursively predict simulator states under the recorded actions using normalized local-coordinate state MSE and orientation rotation-angle errors~\cite{supermimic2026}.
For the motion denoiser update, we freeze the world-model parameters $\phi$ and optimize the denoising Transformer $D_\theta$ and action head $A_\psi$ under $L_{\mathrm{base}}$ in~\Cref{eq:joint-motion-supervision}.
Given a text prompt $c$ and a corrupted reference motion $x_\tau$, the composite denoiser rolls out the clean motion prediction $\hat{x}_0$ from its initial state to the final frame. Although $\phi$ is frozen, gradients propagate through the state transitions of $W_\phi$ into the action head $A_\psi$ and denoising Transformer $D_\theta$, so actions are learned implicitly through the motions they produce.
Following the short-horizon backpropagation through time strategy of SuperMimic~\cite{supermimic2026}, we truncate gradients across fixed-length segments to limit memory use and avoid gradient explosion while carrying states and observation histories forward so the rollout remains continuous.
We also randomly drop text conditioning during base training to support classifier-free guidance (CFG)~\cite{ho2022classifierfree}.

\noindent\textbf{Diffusion inference.}
The base composite denoiser supports standard multi-step flow-matching sampling starting from Gaussian noise $x_{\tau_0} \sim \mathcal{N}(0, I)$ over evenly spaced noise levels toward clean motion.
At each intermediate step $\tau_j$, the denoising Transformer $D_\theta$ processes $x_{\tau_j}$, text $c$, and $\tau_j$, while the action head $A_\psi$ and world model $W_\phi$ roll out a clean-motion prediction $\hat{x}_0$ from the initial state without advancing the physical environment, updating the noisy motion via a standard Euler update $x_{\tau_{j+1}} = x_{\tau_j} + (\tau_{j+1} - \tau_j)(x_{\tau_j} - \hat{x}_0)/\tau_j$.
To strengthen text conditioning, we apply CFG at the action level: text-conditioned and null-text features produce actions $a_k^c$ and $a_k^\varnothing$ from the same observation history, combined as $a_k^{\mathrm{cfg}} = a_k^\varnothing + g(a_k^c - a_k^\varnothing)$ with guidance scale $g$.
At the final denoising step, we replace the world model $W_\phi$ with the physical environment, so the action head $A_\psi$ runs in closed loop on actual observations to execute the motion.

\begin{figure*}[t]
    \centering
    \includegraphics[width=\linewidth]{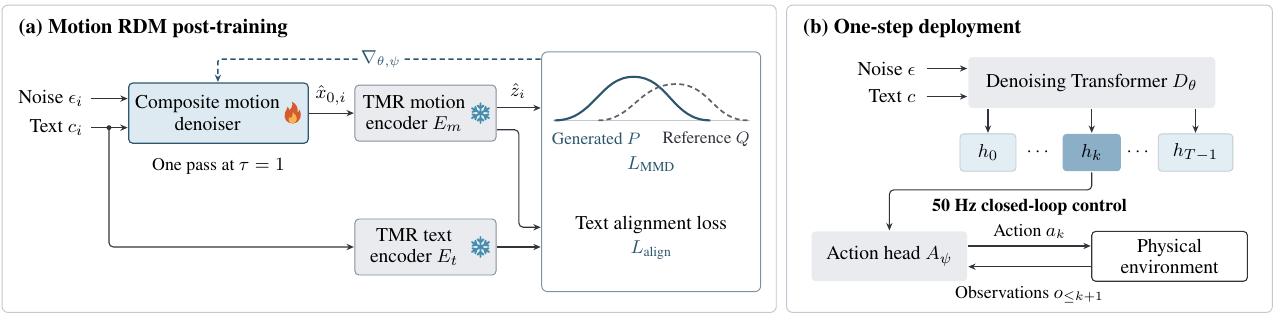}
    \caption{\textbf{Teacher-free Motion RDM post-training and one-step deployment.} \textbf{(a)} A single pass at $\tau=1$ is optimized in representation space via distribution matching ($L_{\mathrm{MMD}}$) and text alignment ($L_{\mathrm{align}}$) without a teacher model. \textbf{(b)} Since it is one-step generation at deployment, the world model and CFG are not necessary; one denoising Transformer pass drives 50~Hz closed-loop proprioceptive control directly in the physical environment.}
    \label{fig:motion-rdm}
\end{figure*}

\subsection{Motion RDM Post-Training and Deployment}
\label{sec:execution}

Although multi-step inference enables the base model to generate motions from text, keeping the world model $W_\phi$ and CFG inside the sampling loop adds latency that hinders real-time humanoid deployment, motivating direct one-step generation.
Since our composite denoiser already operates in motion space and connects directly to a learned motion representation space, we enable direct one-step generation from text via teacher-free post-training with Representation Distribution Matching (RDM)~\cite{feng2026rdm,meng2026virdm}~(\Cref{fig:motion-rdm}a).

\noindent\textbf{Motion RDM.}
Motion RDM extends RDM to the motion domain by matching the distribution $P$ of generated motions against the distribution $Q$ of ground-truth motions in motion representation space.
Following RDM~\cite{feng2026rdm} and ViRDM~\cite{meng2026virdm}, we measure their discrepancy via squared maximum mean discrepancy (MMD):
\begin{equation}
    L_{\mathrm{MMD}}(P, Q)
    = \mathbb{E}_{\hat{z}, \hat{z}' \sim P}\!\left[\kappa(\hat{z}, \hat{z}')\right]
    - 2\,\mathbb{E}_{\hat{z} \sim P,\, z \sim Q}\!\left[\kappa(\hat{z}, z)\right]
    + \mathbb{E}_{z, z' \sim Q}\!\left[\kappa(z, z')\right],
    \label{eq:motion-rdm}
\end{equation}
where $P$ and $Q$ denote the distributions of generated global motion embeddings $\hat{z} = E_f(\hat{x}_0)$ and ground-truth global motion embeddings $z = E_f(x_0)$, respectively, and $\kappa(\hat{z}, z) = \exp(-\|\hat{z} - z\|_2^2 / (2\sigma^2))$ is a Gaussian kernel with bandwidth $\sigma$.
In practice, we estimate these expectations empirically between a batch of generated motion embeddings from $P$ and the precomputed ground-truth motion embeddings representing $Q$.
Minimizing $L_{\mathrm{MMD}}$ aligns the generated motion distribution with the ground-truth distribution in motion representation space without requiring a teacher model.

\noindent\textbf{One-step generation post-training.}
To post-train the base model for direct one-step generation, we sample a batch of $B$ text prompts $\{c_i\}_{i=1}^{B}$ and independent Gaussian noise $\{\epsilon_i\}_{i=1}^{B}$ with $\epsilon_i \sim \mathcal{N}(0, I)$, and run the composite denoiser once at $\tau = 1$ without CFG.
The denoising Transformer $D_\theta$ produces per-frame motion features, and the action head $A_\psi$ rolls out closed-loop physical motions $\{\hat{x}_{0,i}\}_{i=1}^{B}$ through the world model $W_\phi$.
We encode these generated motions with the frozen TMR encoder into global representations $\{\hat{z}_i = E_f(\hat{x}_{0,i})\}_{i=1}^{B}$ and compute $L_{\mathrm{MMD}}$ in~\Cref{eq:motion-rdm} against precomputed training-motion embeddings $z \sim Q$.
We also retain the text-alignment loss $L_{\mathrm{align}}$ from~\Cref{eq:motion-text-alignment} so each generated motion remains faithful to its prompt, yielding the post-training objective:
\begin{equation}
    L_{\mathrm{post}}
    = \frac{L_{\mathrm{MMD}}}{\operatorname{sg}(|L_{\mathrm{MMD}}|) + \delta}
    + L_{\mathrm{align}},
    \label{eq:motion-post-training}
\end{equation}
where $\operatorname{sg}(\cdot)$ is the stop-gradient operator that rescales the MMD loss without propagating gradients through the denominator, and $\delta > 0$ prevents division by zero.

\noindent\textbf{One-step deployment.}
After Motion RDM post-training, no intermediate world-model rollouts are needed: both the world model $W_\phi$ and CFG are removed completely at deployment, and we directly replace $W_\phi$ with the physical environment, a simulator or real humanoid robot~(\Cref{fig:motion-rdm}b).
Given Gaussian noise and a text prompt at $\tau = 1$, the denoising Transformer $D_\theta$ runs once per motion window to produce per-frame features $(h_0, \dots, h_{T-1})$, which the action head $A_\psi$ combines with proprioceptive observations for 50~Hz closed-loop control.

%% file: sections/4_experiments.tex
\section{Experiments}
\label{sec:experiment}
In this section, we evaluate \ours{} for text-driven control of humanoid robots and physics-based characters.
We first describe our experimental setup and implementation details in~\Cref{sec:exp-setup} and compare against existing approaches on Unitree G1 in~\Cref{sec:exp-main}.
We then investigate how shifting from action space to motion space, adding motion representation-space supervision, and applying Motion RDM post-training progressively improve generation quality, training efficiency, and one-step generation~(\Cref{sec:exp-supervision}).
We also show that the base motion denoiser inherently serves as a reference-conditioned tracking policy~(\Cref{sec:exp-tracking}), compare raw-motion objectives in terms of termination rate and episode length~(\Cref{sec:exp-raw}), and extend the same formulation to the physics-based SOMA character~(\Cref{sec:exp-soma}).
Finally, we present qualitative comparisons in both physical simulation and real humanoid deployment in~\Cref{sec:exp-qualitative}.

\subsection{Experimental Setup and Implementation Details}
\label{sec:exp-setup}
\noindent\textbf{Benchmark details.}
Following KIMODO~\cite{rempe2026kimodo}, we evaluate text-driven physical motion generation on Unitree G1 and SOMA using BONES-SEED~\cite{bones2026seed}, a large-scale motion-capture dataset with detailed text descriptions.
It contains 142,220 motion clips, including mirrored sequences, spanning approximately 288 hours, and provides both SOMA and G1 formats.
We use KIMODO's official training and \texttt{test\_content} splits.
The test set contains motion types not seen during training.
We also follow SONIC's keyword-based filtering~\cite{luo2025sonic} to remove sequences involving unsupported scene interactions or movements unsuitable for our physical control setting.
After filtering and preprocessing, our G1 dataset contains 116,931 training sequences and 6,587 test sequences, and we evaluate the entire retained test set.
We represent each motion frame using the motion representation defined in~\Cref{sec:motion-representation}.
G1 and the SOMA physical character have 29 and 66 actuated joint degrees of freedom, respectively, giving motion representations of 73 and 147 dimensions per frame.
We resample motions to 50~Hz and execute control actions at the same frequency.
Each evaluation starts from the reference motion's initial state and runs for its full duration, with the same overview text prompts, initial states, and requested motion lengths across all compared methods.

\noindent\textbf{Physical simulation environment.}
We adopt Isaac Lab 3 with Newton physics and the MuJoCo-Warp solver for GPU-parallel physical simulation.
We collect training rollouts in 4,096 parallel environments.
Joint PD targets are executed at 50~Hz with four physics substeps per step.
During training, following SuperMimic~\cite{supermimic2026}, we randomize friction, joint-target offsets, and the torso center of mass, and pass them as context to the world model $W_\phi$.
Evaluation uses nominal dynamics and the reference initial state.

\noindent\textbf{Baseline methods.}
We compare against both existing paradigms.
For generation-then-tracking, we pair KIMODO~\cite{rempe2026kimodo} with SONIC~\cite{luo2025sonic}, and also include KIMODO paired with a SuperMimic~\cite{supermimic2026} tracker as an additional two-stage reference.
For direct action-space control, we retrain UniPhys~\cite{wu2025uniphys} on BONES-SEED via behavior cloning on SONIC demonstrations in two variants: action-only and state--action, where predicted states serve as auxiliary regularization and only predicted actions are executed.

\begin{table}[t]
    \centering
    \small
    \setlength{\tabcolsep}{4pt}
    \renewcommand{\arraystretch}{1.08}
    \caption{\textbf{Quantitative comparison on Unitree G1 under three TMR evaluators.} Bold and underline mark the best and second-best results (closer to GT for Diversity), and $^*$ denotes UniPhys variants retrained on BONES-SEED. One-step \ours{} + Motion RDM consistently outperforms both action-space UniPhys$^*$ and two-stage generation-then-tracking baselines across train-only and held-out evaluators.}
    \label{tab:g1-main}
    \resizebox{\linewidth}{!}{%
    \begin{tabular}{llcccccccc}
        \toprule
        Evaluator & Method & R@1 $\uparrow$ & R@2 $\uparrow$ & R@3 $\uparrow$ & Whole R@3 $\uparrow$ & FID $\downarrow$ & FID$_{\mathrm{unit}}$ $\downarrow$ & MM-Dist $\downarrow$ & Div. $\rightarrow$ \\
        \midrule
        \multirow{7}{*}{\shortstack{Train-\\only}} & \textcolor{mutedgray}{GT (kinematic)} & \textcolor{mutedgray}{71.1} & \textcolor{mutedgray}{84.1} & \textcolor{mutedgray}{89.5} & \textcolor{mutedgray}{53.1} & \textcolor{mutedgray}{--} & \textcolor{mutedgray}{--} & \textcolor{mutedgray}{32.85} & \textcolor{mutedgray}{56.13} \\
         & KIMODO + SONIC & 71.1 & 83.9 & 88.2 & 58.5 & 205.4 & 0.125 & 34.15 & 55.69 \\
         & KIMODO + SuperMimic & 72.6 & 85.2 & 89.7 & 57.4 & 182.8 & 0.107 & \underline{32.02} & \underline{55.71} \\
         & UniPhys$^*$ (state--action) & 46.2 & 59.6 & 66.3 & 47.2 & 275.8 & 0.170 & 44.12 & 55.38 \\
         & UniPhys$^*$ (action) & 40.7 & 52.8 & 59.7 & 50.2 & 421.0 & 0.261 & 45.74 & 54.20 \\

        \cmidrule(l){2-10}
         & \ours{} (10-step) & \underline{77.1} & \underline{90.5} & \underline{94.7} & \underline{64.5} & \underline{159.6} & \underline{0.098} & 32.05 & 54.99 \\
         \rowcolor{directtint}\cellcolor{white} & \textcolor{directblue}{\textbf{\ours{} + Motion RDM (1-step)}} & \textbf{82.6} & \textbf{93.9} & \textbf{97.2} & \textbf{72.7} & \textbf{156.6} & \textbf{0.096} & \textbf{28.55} & \textbf{55.78} \\
        \midrule
        \multirow{7}{*}{\shortstack{Full-\\data}} & \textcolor{mutedgray}{GT (kinematic)} & \textcolor{mutedgray}{98.2} & \textcolor{mutedgray}{99.8} & \textcolor{mutedgray}{100.0} & \textcolor{mutedgray}{97.9} & \textcolor{mutedgray}{--} & \textcolor{mutedgray}{--} & \textcolor{mutedgray}{13.40} & \textcolor{mutedgray}{60.10} \\
         & KIMODO + SONIC & 71.2 & 83.8 & 88.3 & 54.7 & 302.7 & 0.162 & 36.85 & \underline{59.30} \\
         & KIMODO + SuperMimic & \underline{73.0} & \underline{85.4} & \underline{89.3} & 56.7 & 299.2 & 0.160 & \underline{34.97} & \textbf{59.95} \\
         & UniPhys$^*$ (state--action) & 49.8 & 61.9 & 67.8 & 55.2 & 370.8 & 0.201 & 45.78 & 59.08 \\
         & UniPhys$^*$ (action) & 42.7 & 53.4 & 59.3 & 54.0 & 522.6 & 0.285 & 48.45 & 56.94 \\

        \cmidrule(l){2-10}
         & \ours{} (10-step) & 72.1 & 85.0 & 88.8 & \textbf{63.2} & \underline{297.0} & \underline{0.159} & 37.70 & 58.84 \\
         \rowcolor{directtint}\cellcolor{white} & \textcolor{directblue}{\textbf{\ours{} + Motion RDM (1-step)}} & \textbf{79.4} & \textbf{88.8} & \textbf{92.0} & \underline{57.4} & \textbf{295.6} & \textbf{0.157} & \textbf{34.56} & 59.05 \\
        \midrule
        \multirow{7}{*}{\shortstack{Test-\\only}} & \textcolor{mutedgray}{GT (kinematic)} & \textcolor{mutedgray}{98.2} & \textcolor{mutedgray}{99.8} & \textcolor{mutedgray}{100.0} & \textcolor{mutedgray}{97.5} & \textcolor{mutedgray}{--} & \textcolor{mutedgray}{--} & \textcolor{mutedgray}{5.52} & \textcolor{mutedgray}{26.06} \\
         & KIMODO + SONIC & 68.0 & 81.3 & 86.2 & 54.3 & \underline{46.2} & 0.156 & \underline{14.71} & \textbf{25.65} \\
         & KIMODO + SuperMimic & \textbf{70.1} & \underline{82.7} & \underline{87.1} & \underline{55.3} & 52.5 & 0.174 & 14.77 & \underline{25.60} \\
         & UniPhys$^*$ (state--action) & 51.0 & 63.3 & 69.4 & 55.1 & 52.0 & \underline{0.148} & 18.07 & 25.25 \\
         & UniPhys$^*$ (action) & 43.9 & 56.5 & 62.6 & 53.9 & 78.6 & 0.223 & 19.62 & 24.60 \\

        \cmidrule(l){2-10}
         & \ours{} (10-step) & 68.7 & 81.5 & 86.3 & \textbf{56.1} & \textbf{44.6} & \textbf{0.126} & 15.41 & 25.49 \\
         \rowcolor{directtint}\cellcolor{white} & \textcolor{directblue}{\textbf{\ours{} + Motion RDM (1-step)}} & \underline{70.0} & \textbf{83.1} & \textbf{87.3} & 55.2 & 47.0 & 0.162 & \textbf{14.69} & 25.41 \\
        \bottomrule
    \end{tabular}}
\end{table}

\begin{table}[t]
    \centering
    \footnotesize
    \setlength{\tabcolsep}{5pt}
    \renewcommand{\arraystretch}{1.08}
    \caption{\textbf{Physical metric comparison of generated motions on Unitree G1.} Bold and underline mark the lowest and second-lowest values, respectively, and lower jerk indicates smoother motion. \ours{} achieves physical plausibility comparable to existing physics-based baselines, with Motion RDM further reducing floating and jerk.}
    \label{tab:g1-physical}
    \begin{tabular}{lcccc}
        \toprule
        Method & \shortstack{Penetration $\downarrow$\\(mm)} & \shortstack{Floating $\downarrow$\\(mm)} & \shortstack{Skating $\downarrow$\\(mm/frame)} & \shortstack{Jerk $\downarrow$\\(m/s$^3$)} \\
        \midrule
        \textcolor{mutedgray}{GT (kinematic)} & \textcolor{mutedgray}{6.37} & \textcolor{mutedgray}{0.50} & \textcolor{mutedgray}{1.69} & \textcolor{mutedgray}{95.6} \\
        KIMODO + SONIC & \underline{1.74} & 0.08 & \textbf{1.73} & 81.5 \\
        KIMODO + SuperMimic & 1.88 & 0.11 & 3.11 & 81.9 \\
        UniPhys$^*$ (state--action) & \textbf{1.70} & 0.09 & \underline{1.77} & \textbf{67.2} \\
        UniPhys$^*$ (action) & 1.93 & 0.18 & 2.18 & 110.0 \\
        \midrule
        \ours{} (10-step) & 1.82 & \underline{0.06} & 2.05 & 90.2 \\
        \rowcolor{directtint}\textcolor{directblue}{\textbf{\ours{} + Motion RDM (1-step)}} & 1.86 & \textbf{0.03} & 2.13 & \underline{71.5} \\
        \bottomrule
    \end{tabular}
\end{table}

\noindent\textbf{Evaluators and evaluation metrics.}
For SOMA, we use KIMODO's released TMR evaluator~\cite{rempe2026kimodo,petrovich2023tmr}, trained on the full Rigplay dataset.
During SOMA training, representation-space supervision uses a separate TMR model trained only on the BONES-SEED training split, so KIMODO's Rigplay evaluator is strictly unseen.
For G1, we train TMR evaluators on the training split, full dataset, and test split of BONES-SEED, and report results under all three.
During training, we use only the TMR model trained on the training split for motion representation-space supervision.
Our evaluation metrics cover motion quality, text alignment, diversity, physical plausibility, and tracking accuracy:
\begin{itemize}
    \setlength{\itemsep}{2pt}
    \setlength{\parsep}{0pt}
    \item \textbf{Generation quality and text alignment.} We report FID between Gaussians fitted to generated and reference motion features (and FID$_{\mathrm{unit}}$ on $L_2$-normalized features), text-to-motion retrieval accuracy at Top-1/2/3 among 32 candidates~\cite{humanml3d} and whole-set Top-3 over all test motions (R-Precision), mean paired text--motion feature distance (MM-Dist), and mean distance across 300 random motion pairs (Diversity).
    \item \textbf{Physical plausibility.} Computed directly from trajectories and collision geometry independently of the TMR evaluators, we measure ground penetration (mean depth of the lowest body point below ground, mm), floating (mean excess height above a 5~mm ground tolerance, mm), foot skating (mean horizontal foot displacement across consecutive frames within 5~mm of the ground, mm/frame), and jerk (mean third time derivative magnitude of body positions, m/s$^3$).
    \item \textbf{Tracking accuracy.} We report success rate (percentage of clips completed without root-height or tilt termination), normalized tracking reward up to termination, mean body-position errors in world coordinates (g-MPJPE), root- and heading-aligned coordinates (MPJPE), and root-aligned coordinates (MPJPE-L) in mm, body velocity (Vel., mm/frame) and acceleration (Acc., mm/frame$^2$) errors, mean absolute joint-angle error (Joint, rad), root-position error (Root pos., m), and relative 3D root-rotation angle error (Root rot., deg).
\end{itemize}

\begin{figure}[t]
    \centering
    \includegraphics[width=\linewidth]{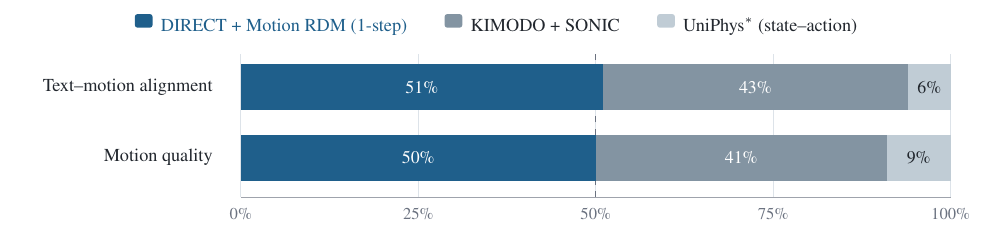}
    \caption{\textbf{Human preference study on Unitree G1.} Blinded three-way preference shares from 10 participants over 20 unique prompts sampled from the \texttt{test\_content} split (200 responses per criterion). One-step \ours{} + Motion RDM is preferred most often over two-stage KIMODO + SONIC and action-space UniPhys$^*$ (state--action) for both text--motion alignment (51\% vs.\ 43\% and 6\%) and motion quality (50\% vs.\ 41\% and 9\%).}
    \label{fig:control-user-study}
\end{figure}

\begin{figure}[t]
    \centering
    \includegraphics[width=\linewidth]{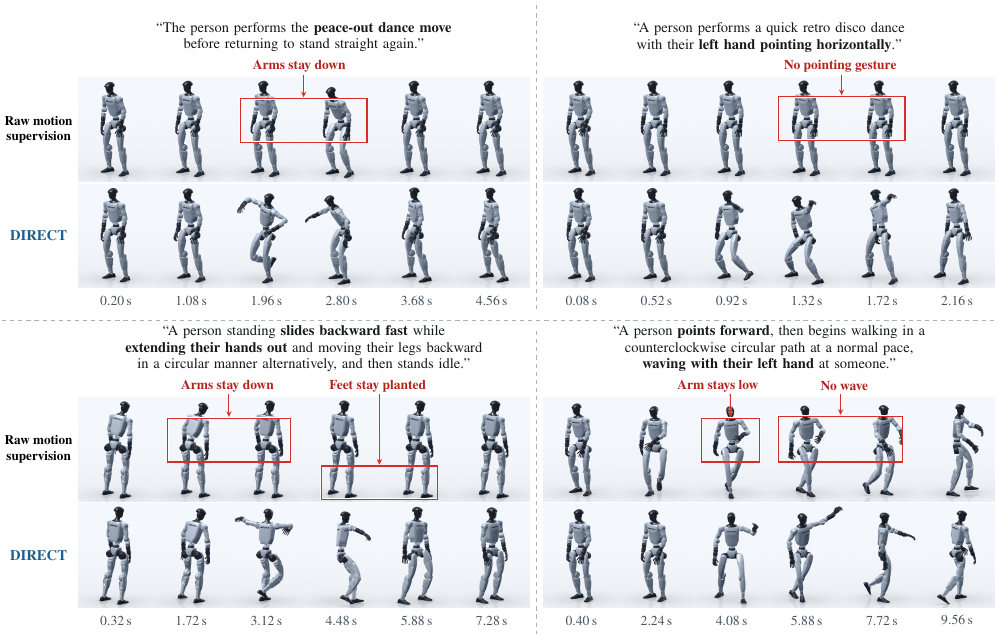}
    \caption{\textbf{Qualitative effect of motion representation-space supervision.} We compare raw-motion supervision alone against \ours{} with perceptual and text-alignment supervision across four prompts (six matched timestamps each, both using 10 denoising steps). Red boxes highlight missed gestures and stationary poses under raw-motion training, whereas representation-space supervision enables \ours{} to produce expressive, text-faithful motions.}
    \label{fig:representation-qualitative}
\end{figure}

\noindent\textbf{Training and inference details.}
Following KIMODO~\cite{rempe2026kimodo}, text prompts are encoded with frozen LLM2Vec~\cite{behnamghader2024llm2vec}.
The denoising Transformer $D_\theta$ has 12 layers, 6 heads, and hidden width 768 over windows up to 500 frames, while the action head $A_\psi$ is a 4-layer MLP with hidden widths 2048, 1024, 512, and 256 conditioned on 10 past proprioceptive frames.
We train on a single NVIDIA RTX PRO 6000 Blackwell GPU using the Adam optimizer~\cite{kingma2015adam} with batch size 64 for the controller, 2,048 eight-step windows for the world model $W_\phi$, and 32-frame truncated BPTT~\cite{supermimic2026}.
Base training runs for 50k iterations with a cosine learning rate starting at $2\times10^{-4}$, 0.1 text dropout for CFG~\cite{ho2022classifierfree}, $\gamma=0.99$, $\lambda_{\mathrm{perc}}=1.0$, $\lambda_{\mathrm{feat}}=0.2$, $\lambda_{\mathrm{align}}=0.2$, and $\eta=0.1$.
Motion RDM post-training runs for 1k iterations with a constant learning rate of $2\times10^{-6}$, kernel bandwidth $\sigma$ set to $0.5\times$ the median pairwise training-embedding distance, and continued alternating updates of the world model $W_\phi$.
At inference, we evaluate both 10-step base sampling and one-step Motion RDM generation.
The full 50k base and 1k post-training run uses approximately 1.7~EFLOPs on one GPU, compared with roughly 2,000~EFLOPs for KIMODO + SONIC based on their published training setups.

\begin{table}[t]
    \centering
    \small
    \setlength{\tabcolsep}{4pt}
    \renewcommand{\arraystretch}{1.12}
    \caption{\textbf{Ablation on motion space, motion representation space, and Motion RDM on Unitree G1.} Action-space w/o $W_\phi$ trains the same architecture directly in action space without the differentiable world model; Raw motion supervision trains in motion space with $L_{\mathrm{raw}}$ alone; \ours{} adds perceptual ($L_{\mathrm{perc}}$) and text-alignment ($L_{\mathrm{align}}$) supervision. Bold and underline mark the best and second-best results (closer to GT in~\Cref{tab:g1-main} for Diversity). Moving from action space to motion space, adding motion representation-space supervision, and applying Motion RDM each yield substantial gains.}
    \label{tab:g1-base-one-step}
    \resizebox{\linewidth}{!}{%
    \begin{tabular}{llcccccccc}
        \toprule
        Evaluator & Method & R@1 $\uparrow$ & R@2 $\uparrow$ & R@3 $\uparrow$ & Whole R@3 $\uparrow$ & FID $\downarrow$ & FID$_{\mathrm{unit}}$ $\downarrow$ & MM-Dist $\downarrow$ & Div. $\rightarrow$ \\
        \midrule
        \multirow{7}{*}{\shortstack{Train-\\only}} & Action-space w/o $W_\phi$ (10-step) & 14.6 & 23.2 & 29.3 & 14.8 & 1930.2 & 1.200 & 53.65 & 30.75 \\
        \cmidrule(l){2-10}
         & Raw motion supervision (1-step) & 41.1 & 50.3 & 55.0 & 31.3 & 673.1 & 0.414 & 46.60 & 52.90 \\
         & Raw motion supervision (10-step) & 55.1 & 69.7 & 75.8 & 45.3 & 252.9 & 0.155 & 40.59 & 55.64 \\
        \cmidrule(l){2-10}
         & \ours{} (1-step) & \underline{81.5} & \underline{92.8} & \underline{96.4} & \underline{65.1} & 171.0 & 0.105 & \underline{28.85} & \textbf{55.93} \\
         & \ours{} (10-step) & 77.1 & 90.5 & 94.7 & 64.5 & \underline{159.6} & \underline{0.098} & 32.05 & 54.99 \\
        \cmidrule(l){2-10}
         & Raw motion supervision + Motion RDM (1-step) & 70.9 & 85.0 & 90.0 & 52.8 & 211.1 & 0.130 & 34.67 & 55.55 \\
         \rowcolor{directtint}\cellcolor{white} & \textcolor{directblue}{\textbf{\ours{} + Motion RDM (1-step)}} & \textbf{82.6} & \textbf{93.9} & \textbf{97.2} & \textbf{72.7} & \textbf{156.6} & \textbf{0.096} & \textbf{28.55} & \underline{55.78} \\
        \midrule
        \multirow{7}{*}{\shortstack{Full-\\data}} & Action-space w/o $W_\phi$ (10-step) & 13.9 & 21.9 & 28.3 & 17.8 & 2172.6 & 1.183 & 56.99 & 32.41 \\
        \cmidrule(l){2-10}
         & Raw motion supervision (1-step) & 41.4 & 50.8 & 56.9 & 35.6 & 824.6 & 0.442 & 49.34 & 56.93 \\
         & Raw motion supervision (10-step) & 56.9 & 69.5 & 75.2 & 46.9 & 378.3 & 0.203 & 43.86 & \underline{59.55} \\
        \cmidrule(l){2-10}
         & \ours{} (1-step) & \underline{78.6} & \underline{88.7} & \underline{91.8} & 56.5 & 322.3 & 0.173 & \textbf{34.36} & 58.96 \\
         & \ours{} (10-step) & 72.1 & 85.0 & 88.8 & \textbf{63.2} & \underline{297.0} & \underline{0.159} & 37.70 & 58.84 \\
        \cmidrule(l){2-10}
         & Raw motion supervision + Motion RDM (1-step) & 65.1 & 77.6 & 82.6 & 49.8 & 353.6 & 0.191 & 40.09 & \textbf{59.56} \\
         \rowcolor{directtint}\cellcolor{white} & \textcolor{directblue}{\textbf{\ours{} + Motion RDM (1-step)}} & \textbf{79.4} & \textbf{88.8} & \textbf{92.0} & \underline{57.4} & \textbf{295.6} & \textbf{0.157} & \underline{34.56} & 59.05 \\
        \midrule
        \multirow{7}{*}{\shortstack{Test-\\only}} & Action-space w/o $W_\phi$ (10-step) & 18.9 & 29.5 & 36.8 & 14.6 & 414.3 & 1.179 & 24.89 & 12.07 \\
        \cmidrule(l){2-10}
         & Raw motion supervision (1-step) & 41.8 & 52.2 & 57.3 & 32.3 & 154.6 & 0.440 & 19.41 & 23.26 \\
         & Raw motion supervision (10-step) & 57.8 & 71.3 & 76.9 & 52.4 & 49.2 & 0.140 & 16.93 & 25.44 \\
        \cmidrule(l){2-10}
         & \ours{} (1-step) & 67.1 & 79.8 & 84.8 & 45.5 & 70.2 & 0.199 & \underline{15.07} & 25.22 \\
         & \ours{} (10-step) & \underline{68.7} & \underline{81.5} & \underline{86.3} & \textbf{56.1} & \underline{44.6} & \underline{0.126} & 15.41 & \underline{25.49} \\
        \cmidrule(l){2-10}
         & Raw motion supervision + Motion RDM (1-step) & 66.1 & 79.6 & 84.4 & 48.5 & \textbf{40.4} & \textbf{0.115} & 15.50 & \textbf{25.76} \\
         \rowcolor{directtint}\cellcolor{white} & \textcolor{directblue}{\textbf{\ours{} + Motion RDM (1-step)}} & \textbf{70.0} & \textbf{83.1} & \textbf{87.3} & \underline{55.2} & 47.0 & 0.162 & \textbf{14.69} & 25.41 \\
        \bottomrule
    \end{tabular}}
\end{table}

\subsection{Comparison with Text-Driven Humanoid Control Baselines}
\label{sec:exp-main}
\noindent\textbf{Quantitative comparison.}
\Cref{tab:g1-main} compares \ours{} against action-space UniPhys$^*$ and two-stage generation-then-tracking baselines on Unitree G1.
Shifting direct control from action space to motion space yields dramatic gains across all three TMR evaluators: under the held-out full-data TMR evaluator, one-step \ours{} + Motion RDM outperforms both UniPhys$^*$ variants by over \textbf{24 percentage points} in R@3 (92.0\% vs.\ 67.8\% and 59.3\%) with substantially lower FID.
Without a separate tracking policy, one-step \ours{} + Motion RDM also surpasses two-stage KIMODO + SONIC not only on the train-only evaluator (156.6 vs.\ 205.4 FID), but crucially on the unseen full-data and test-only TMR evaluators as well (92.0\% vs.\ 88.3\% and 87.3\% vs.\ 86.2\% R@3), confirming that these gains do not stem from overfitting the training TMR encoder.
The 10-step base \ours{} model attains the lowest test-only FID (\textbf{44.6}) and highest held-out whole-set R@3.
Even when SONIC is replaced with the newer, stronger SuperMimic tracker (KIMODO + SuperMimic), one-step \ours{} + Motion RDM still outperforms it across both train-only and held-out evaluators as well as in physical smoothness.

Evaluated independently of the TMR evaluators in~\Cref{tab:g1-physical}, \ours{} achieves physical plausibility comparable to existing physics-based baselines, reducing ground penetration and floating dramatically relative to retargeted kinematic GT.
Notably, Motion RDM further improves motion smoothness, achieving the lowest floating (\textbf{0.03}~mm) and lowering jerk from 90.2 to \textbf{71.5}~m/s$^3$ (smoother than both KIMODO + SONIC and KIMODO + SuperMimic) without sacrificing text alignment.

\noindent\textbf{User study.}
To evaluate perceptual quality beyond metrics, we conduct a blinded, randomized three-way preference study comparing one-step \ours{} + Motion RDM against two-stage KIMODO + SONIC and action-space UniPhys$^*$ (state--action) on Unitree G1 across 20 unique prompts sampled from \texttt{test\_content} with 10 participants (200 judgments per criterion).
As shown in~\Cref{fig:control-user-study}, \ours{} is preferred most often on both criteria, receiving \textbf{51\%} of votes for text--motion alignment and \textbf{50\%} for motion quality, compared with 43\% and 41\% for KIMODO + SONIC and 6\% and 9\% for UniPhys$^*$ (state--action).
These blinded human preferences corroborate our quantitative metrics, confirming stronger semantic fidelity and perceptual motion quality in a single denoising step.

\begin{figure}[t]
    \centering
    \includegraphics[width=\linewidth]{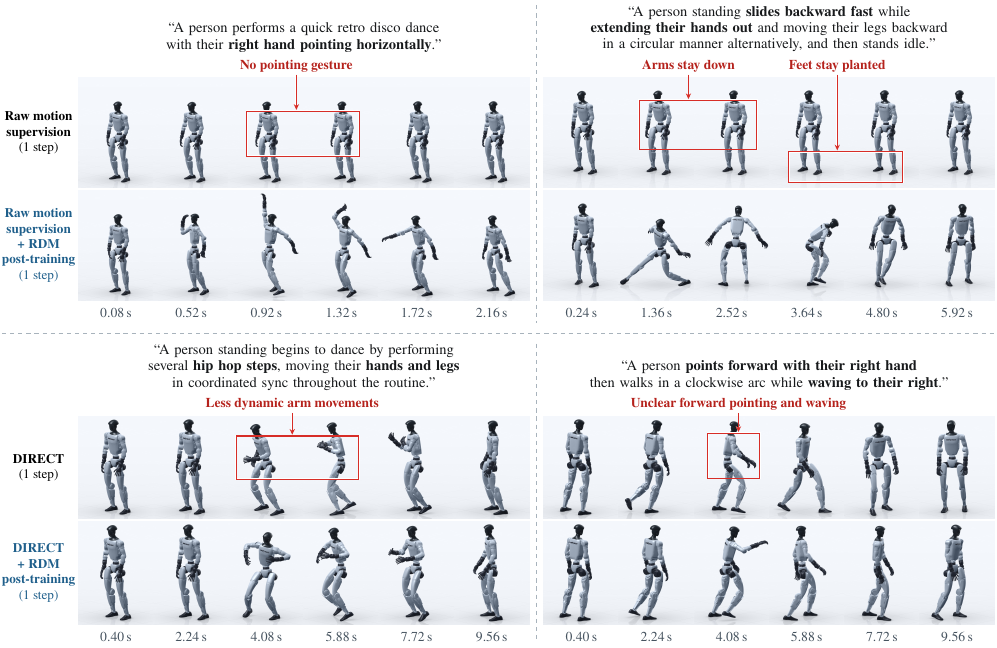}
    \caption{\textbf{Qualitative effect of Motion RDM on one-step generation.} Each pair compares one-step generation before and after Motion RDM post-training across six matched timestamps. \textbf{Top:} Model trained with raw-motion supervision. \textbf{Bottom:} Full \ours{} model. Red boxes highlight missed gestures, stationary feet, and weaker arm dynamics before post-training, whereas after Motion RDM post-training, the model produces sharper, more expressive one-step motions.}
    \label{fig:rdm-qualitative}
\end{figure}

\begin{figure}[t]
    \centering
    \includegraphics[width=0.72\linewidth]{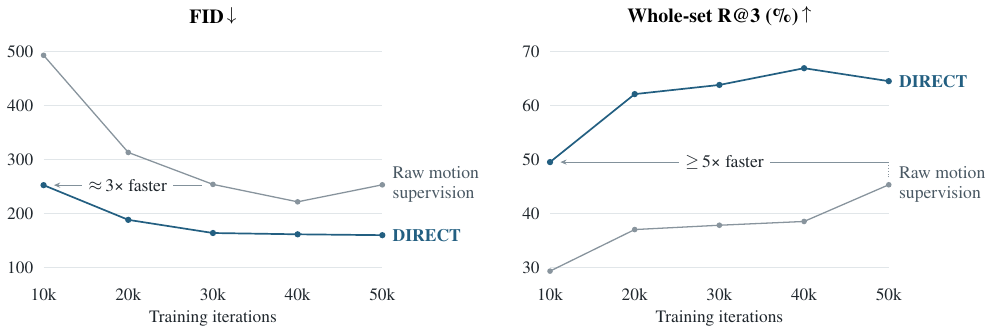}
    \caption{\textbf{Training efficiency of motion representation-space supervision.} Adding perceptual and text-alignment supervision in motion representation space dramatically accelerates convergence, reaching comparable FID in $\approx 3\times$ fewer iterations and surpassing raw-motion-only supervision's 50k whole-set R@3 in $\ge 5\times$ fewer iterations.}
    \label{fig:training-efficiency}
\end{figure}

\begin{table}[t]
    \centering
    \small
    \setlength{\tabcolsep}{4pt}
    \renewcommand{\arraystretch}{1.12}
    \caption{\textbf{Zero-shot motion tracking on Unitree G1.} Evaluating the base \ours{} model at zero noise ($\tau=0$) without tracking-specific fine-tuning achieves 99.3\% success and lower local pose and joint errors than SONIC (21.0 vs.\ 28.7~mm MPJPE; 0.049 vs.\ 0.100~rad joint error). Bold marks the best result per column.}
    \label{tab:tracking}
    \resizebox{\linewidth}{!}{%
    \begin{tabular}{lcccccccccc}
        \toprule
        Method & Success $\uparrow$ & Reward $\uparrow$ & \shortstack{g-MPJPE $\downarrow$\\(mm)} & \shortstack{MPJPE $\downarrow$\\(mm)} & \shortstack{MPJPE-L $\downarrow$\\(mm)} & \shortstack{Vel. $\downarrow$\\(mm/frame)} & \shortstack{Acc. $\downarrow$\\(mm/frame$^2$)} & \shortstack{Joint $\downarrow$\\(rad)} & \shortstack{Root pos. $\downarrow$\\(m)} & \shortstack{Root rot. $\downarrow$\\($^\circ$)} \\
        \midrule
        SONIC & \textbf{99.95\%} & \textbf{0.900} & \textbf{117} & 28.7 & \textbf{27.3} & \textbf{3.25} & 1.07 & 0.100 & \textbf{0.112} & \textbf{3.6} \\
        \midrule
        \rowcolor{directtint}\ours{} (zero-noise base) & 99.3\% & \textbf{0.900} & 263 & \textbf{21.0} & 28.4 & 4.04 & \textbf{1.02} & \textbf{0.049} & 0.259 & 6.5 \\
        \bottomrule
    \end{tabular}}
\end{table}

\subsection{Ablation on Motion Space, Motion Representation Space, and Motion RDM}
\label{sec:exp-supervision}
\noindent\textbf{Action space vs.\ motion space.}
\Cref{tab:g1-base-one-step} isolates each component of \ours{}.
Training the same bidirectional Transformer directly in action space without $W_\phi$ (Action-space w/o $W_\phi$) collapses (only 28.3\% R@3 and 2172.6 FID under the full-data TMR evaluator), because predicting full-window actions without closed-loop state rollouts causes compounding errors and frequent falls, unlike autoregressive UniPhys$^*$.
Adding the differentiable world model $W_\phi$ to shift training into motion space with raw-motion supervision alone (Raw motion supervision) lifts 10-step full-data R@3 to 75.2\% and cuts FID by \textbf{5.7$\times$} to 378.3, already surpassing UniPhys$^*$ (state--action) in R-Precision across all three evaluators.

\noindent\textbf{Motion representation-space supervision.}
Adding perceptual ($L_{\mathrm{perc}}$) and text-alignment ($L_{\mathrm{align}}$) supervision yields large gains for both 10-step and naive 1-step generation.
Under the full-data TMR evaluator, it reduces 10-step FID from 378.3 to \textbf{297.0} (lifting whole-set R@3 from 46.9\% to \textbf{63.2\%}) and cuts naive 1-step FID by over 60\% (from 824.6 to \textbf{322.3}), with consistent gains on the train-only and test-only evaluators.
Qualitatively in~\Cref{fig:representation-qualitative}, raw-motion supervision alone misses fine-grained upper-body gestures or keeps the feet planted, whereas representation-space supervision produces expressive, text-faithful behaviors.

\noindent\textbf{Motion RDM post-training.}
Teacher-free Motion RDM enables direct one-step generation to match or surpass 10-step sampling for both models while removing $W_\phi$ and CFG completely.
Applied to raw-motion-only training, Motion RDM rescues one-step generation and attains the lowest test-only FID (\textbf{40.4}); applied to full \ours{}, it reduces one-step test-only FID by \textbf{33\%} (70.2 to \textbf{47.0}) and reaches the highest R@3 across all three evaluators (\textbf{97.2\%}, \textbf{92.0\%}, and \textbf{87.3\%}).
In~\Cref{fig:rdm-qualitative}, Motion RDM recovers missed gestures and footwork from one-step raw-motion rollouts (top) and sharpens arm dynamics and pointing over one-step base \ours{} before post-training (bottom).

\noindent\textbf{Training efficiency.}
\Cref{fig:training-efficiency} tracks FID and whole-set R@3 across training iterations under the train-only TMR evaluator.
Representation-space supervision matches raw-motion-only FID in \textbf{3$\times$ fewer} iterations (10k vs.\ 30k) and surpasses raw-motion-only's 50k whole-set R@3 by just 10k iterations (over \textbf{5$\times$ faster}).

\begin{table}[t]
    \centering
    \small
    \caption{\textbf{Ablation on the raw-motion objective at 10k training iterations.} Naive MSE and $L_1$ losses suffer frequent early falls, whereas the survival-weighted tracking-reward objective lowers termination rate to 3.9\% and sustains full-clip execution.}
    \label{tab:raw-objective}
    \begin{tabular}{lcc}
        \toprule
        Objective & Termination rate $\downarrow$ & Episode length $\uparrow$ \\
        \midrule
        MSE & 64.1\% & 116.9 \\
        $L_1$ & 79.6\% & 87.5 \\
        Tracking reward without survival weighting & 5.3\% & 253.9 \\
        \rowcolor{directtint}Tracking reward with survival weighting & \textbf{3.9\%} & \textbf{256.7} \\
        \bottomrule
    \end{tabular}

    \vspace{8pt}
    \setlength{\tabcolsep}{4pt}
    \renewcommand{\arraystretch}{1.12}
    \caption{\textbf{Quantitative comparison on the SOMA character under KIMODO's TMR evaluator.} Bold and underline mark the best and second-best results (closer to GT for Diversity), and $^*$ denotes UniPhys variants retrained on BONES-SEED. One-step \ours{} + Motion RDM substantially outperforms action-space UniPhys$^*$ and matches or surpasses two-stage KIMODO + SOMA tracker.}
    \label{tab:soma-main}
    \resizebox{\linewidth}{!}{%
    \begin{tabular}{lccccccc}
        \toprule
        Method & R@1 $\uparrow$ & R@2 $\uparrow$ & R@3 $\uparrow$ & Whole R@3 $\uparrow$ & FID$_{\mathrm{unit}}$ $\downarrow$ & MM-Dist $\downarrow$ & Div. $\rightarrow$ \\
        \midrule
        \textcolor{mutedgray}{GT (kinematic)} & \textcolor{mutedgray}{87.8} & \textcolor{mutedgray}{97.6} & \textcolor{mutedgray}{99.5} & \textcolor{mutedgray}{82.9} & \textcolor{mutedgray}{--} & \textcolor{mutedgray}{0.396} & \textcolor{mutedgray}{1.363} \\
        KIMODO + SOMA tracker & 76.9 & 88.7 & 92.9 & \textbf{59.8} & \textbf{0.196} & 0.710 & \textbf{1.370} \\
        UniPhys$^*$ (state--action) & 52.6 & 69.2 & 76.8 & 54.7 & 0.466 & 1.084 & 1.337 \\
        UniPhys$^*$ (action) & 47.4 & 63.0 & 71.2 & 56.4 & 0.606 & 1.153 & 1.255 \\
        \midrule
        \ours{} (10-step) & \underline{78.1} & \underline{90.0} & \underline{93.5} & 56.8 & \underline{0.197} & \textbf{0.700} & \underline{1.372} \\
        \rowcolor{directtint}\textcolor{directblue}{\textbf{\ours{} + Motion RDM (1-step)}} & \textbf{78.3} & \textbf{90.2} & \textbf{93.7} & \underline{57.1} & 0.201 & \underline{0.702} & 1.375 \\
        \bottomrule
    \end{tabular}}

    \vspace{8pt}
    \footnotesize
    \setlength{\tabcolsep}{5pt}
    \caption{\textbf{Physical metric comparison of generated motions on the SOMA character.} Bold and underline mark the lowest and second-lowest values, respectively, and lower jerk indicates smoother motion. \ours{} achieves physical plausibility comparable to existing physics-based baselines while substantially reducing floating and jerk relative to UniPhys$^*$.}
    \label{tab:soma-physical}
    \begin{tabular}{lcccc}
        \toprule
        Method & \shortstack{Penetration $\downarrow$\\(mm)} & \shortstack{Floating $\downarrow$\\(mm)} & \shortstack{Skating $\downarrow$\\(mm/frame)} & \shortstack{Jerk $\downarrow$\\(m/s$^3$)} \\
        \midrule
        \textcolor{mutedgray}{GT (kinematic)} & \textcolor{mutedgray}{1.30} & \textcolor{mutedgray}{13.09} & \textcolor{mutedgray}{0.28} & \textcolor{mutedgray}{97.9} \\
        KIMODO + SOMA tracker & \textbf{1.97} & \textbf{0.21} & \textbf{1.06} & \textbf{79.0} \\
        UniPhys$^*$ (state--action) & \underline{2.06} & 0.57 & \underline{1.19} & 113.1 \\
        UniPhys$^*$ (action) & 2.78 & 0.94 & 1.55 & 229.7 \\
        \midrule
        \ours{} (10-step) & 3.06 & \underline{0.43} & 1.23 & \underline{96.0} \\
        \rowcolor{directtint}\textcolor{directblue}{\textbf{\ours{} + Motion RDM (1-step)}} & 3.18 & 0.46 & 1.22 & 99.8 \\
        \bottomrule
    \end{tabular}
\end{table}

\subsection{Motion Denoiser as Tracking Policy}
\label{sec:exp-tracking}
Unlike action-space policies that cannot track arbitrary reference motions without a separate controller or two-stage pipelines that require training a dedicated RL tracker such as SONIC, formulating direct control as a motion-space denoiser makes reference tracking the zero-noise ($\tau=0$) boundary case of the same model.
We therefore evaluate the trained base \ours{} model directly on clean reference motions at $\tau=0$ without any tracking-specific fine-tuning or action demonstrations.

In \Cref{tab:tracking}, \ours{} achieves a success rate of \textbf{99.3\%} and tracking reward of \textbf{0.900} at the reported precision.
Local pose tracking is more accurate than SONIC: MPJPE decreases from 28.7 to \textbf{21.0}~mm and joint-angle error decreases from 0.100 to \textbf{0.049}~rad.
Because \ours{} intentionally excludes global root coordinates and reference-tracking error terms from its proprioceptive observations to support mocap-free real-robot deployment, it exhibits larger open-loop global root drift (g-MPJPE and root position) than SONIC while achieving substantially lower local pose and joint errors.
The high tracking success and accurate local poses demonstrate that \ours{} inherently learns reference-conditioned tracking through motion denoising.

\begin{figure}[t]
    \centering
    \includegraphics[width=\linewidth]{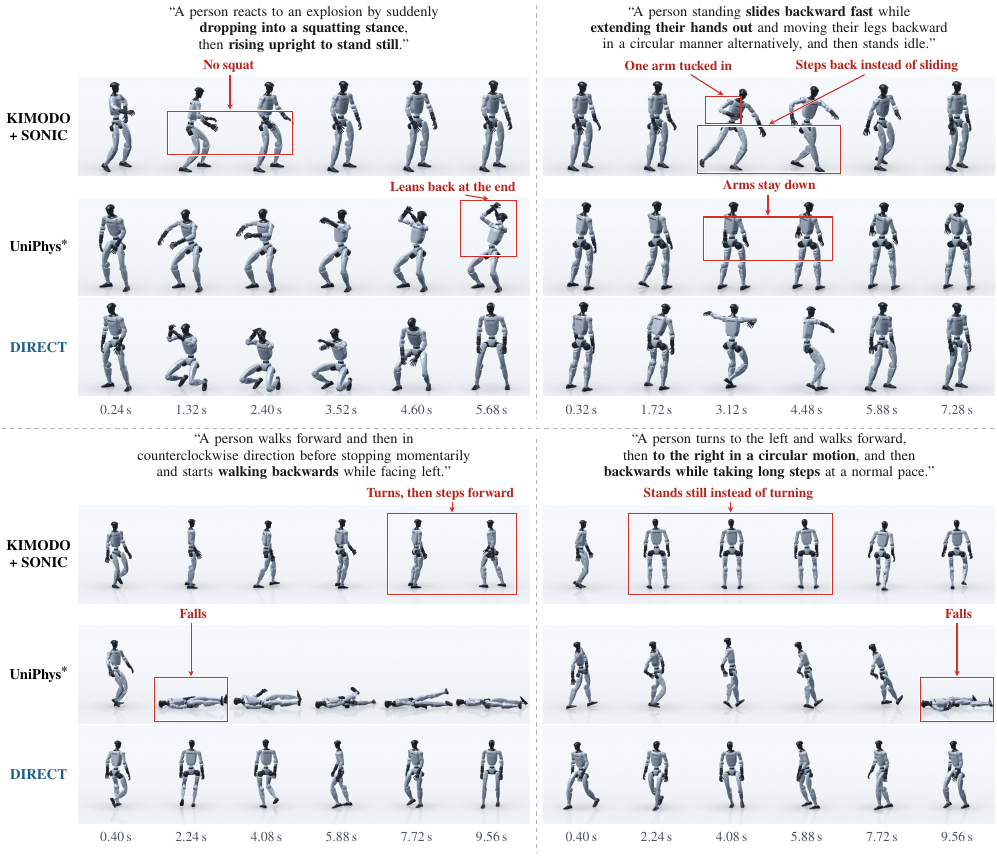}
    \caption{\textbf{Qualitative comparison on Unitree G1.} We compare one-step \ours{} + Motion RDM against two-stage KIMODO + SONIC and action-space UniPhys$^*$ (state--action, retrained on BONES-SEED) across four prompts at six matched timestamps each. Red boxes highlight baseline failures including missed squats, tucked or lowered arms, incorrect turns, and falls, whereas \ours{} consistently executes accurate, stable, text-faithful motions.}
    \label{fig:qualitative-results}
\end{figure}

\begin{figure}[t]
    \centering
    \includegraphics[width=\linewidth]{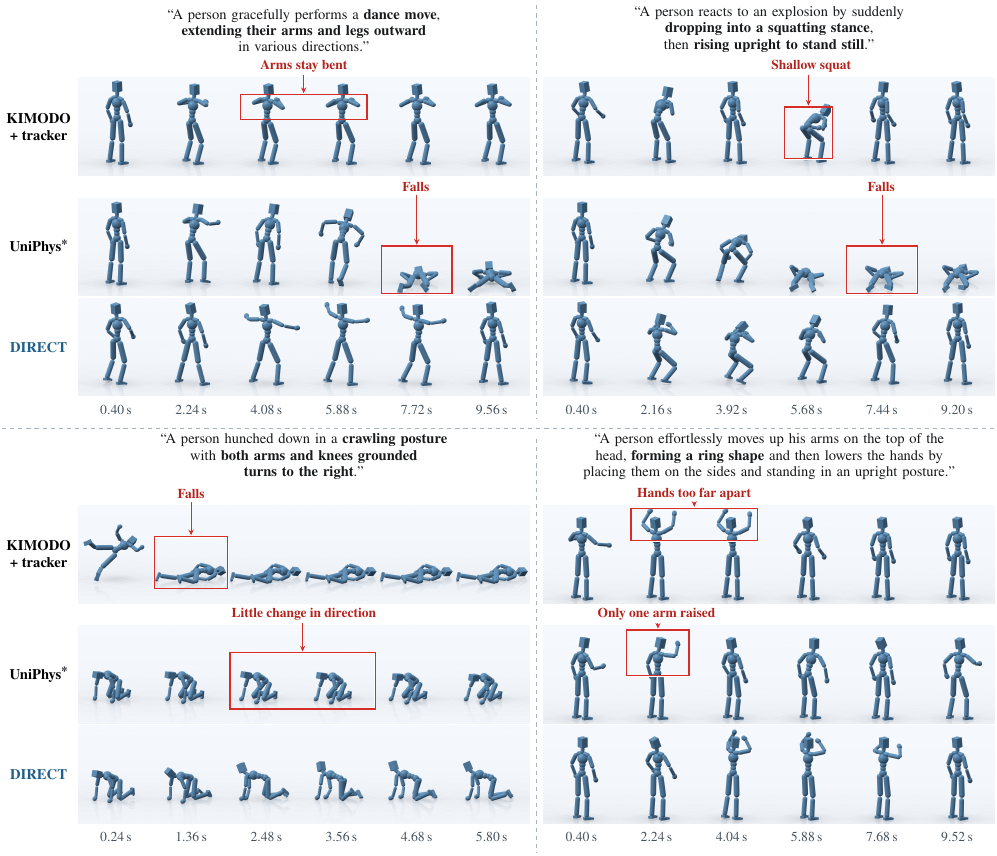}
    \caption{\textbf{Qualitative comparison on the physics-based SOMA character.} We compare one-step \ours{} + Motion RDM against two-stage KIMODO + SOMA tracker and action-space UniPhys$^*$ (state--action, retrained on BONES-SEED) across four prompts at six matched timestamps each. Red boxes highlight baseline failures including falls, shallow squats, incomplete arm poses, and missed turns, whereas one-step \ours{} smoothly executes every requested posture and contact-rich transition.}
    \label{fig:soma-qualitative}
\end{figure}

\subsection{Ablation on Raw-Motion Objective}
\label{sec:exp-raw}
We compare the tracking-reward objective from~\Cref{sec:raw} with direct MSE and $L_1$ supervision, including tracking-reward variants with and without survival weighting.
\Cref{tab:raw-objective} reports termination rate and average episode length at 10k training iterations.
MSE and $L_1$ lead to frequent early terminations, with rates of 64.1\% and 79.6\% and average episode lengths of 116.9 and 87.5 frames, respectively.
Both tracking-reward variants sustain much longer execution (limited by clip duration), reducing termination rates to 3.9--5.3\% and extending average episode lengths to 253.9--256.7 frames.
These results confirm that standard kinematic MSE and $L_1$ regression are ill-suited to physical rollouts where post-fall errors dominate gradients, whereas bounded tracking rewards with soft survival weighting reduce early terminations by over \textbf{16$\times$} (from 64.1\% to \textbf{3.9\%}).

\subsection{Extension to the Physics-Based SOMA Character}
\label{sec:exp-soma}
To test whether our framework generalizes beyond humanoids to physics-based virtual characters, we apply the exact same training and post-training pipeline to the SOMA character on BONES-SEED and evaluate it under KIMODO's unseen Rigplay TMR evaluator~(\Cref{tab:soma-main}) and physical metrics~(\Cref{tab:soma-physical}).
Both 10-step \ours{} and one-step \ours{} + Motion RDM outperform retrained action-space UniPhys$^*$ by wide margins, lifting R@3 from 76.8\% to \textbf{93.7\%} and cutting FID$_{\mathrm{unit}}$ by more than half (0.466 to \textbf{0.197} and \textbf{0.201}).
Trained solely on BONES-SEED without a separate tracker, one-step \ours{} + Motion RDM also surpasses two-stage KIMODO + SOMA tracker on R@1/2/3 (\textbf{93.7\%} vs.\ 92.9\% R@3) and MM-Dist while closely matching it on FID$_{\mathrm{unit}}$ (0.201 vs.\ 0.196), improving all retrieval metrics over 10-step \ours{} in a single step without the world model or CFG.
On physical metrics~(\Cref{tab:soma-physical}), \ours{} substantially reduces floating and jerk relative to UniPhys$^*$ (matching kinematic GT smoothness at 96.0--99.8~m/s$^3$) while maintaining comparable contact quality.
Qualitative rollouts in~\Cref{fig:soma-qualitative} further confirm smooth, balanced execution across dynamic and contact-rich prompts.
Together, these results show that \ours{} transfers seamlessly from humanoid robots to articulated physics-based characters.

\subsection{Qualitative Comparison and Real-Robot Deployment}
\label{sec:exp-qualitative}
\Cref{fig:qualitative-results} presents prompt-matched qualitative comparisons on Unitree G1 against two-stage KIMODO + SONIC and the retrained action-space baseline UniPhys$^*$ (state--action).
Across all four prompts, \ours{} exhibits clearly stronger semantic fidelity and physical stability than both paradigms.
As shown in~\Cref{fig:soma-qualitative}, the same advantages carry over directly to the physics-based SOMA character, where one-step \ours{} + Motion RDM likewise outperforms both KIMODO + SOMA tracker and UniPhys$^*$ in balance, turning accuracy, and fine-grained upper-body posture.

\begin{figure}[t]
    \centering
    \includegraphics[width=\linewidth]{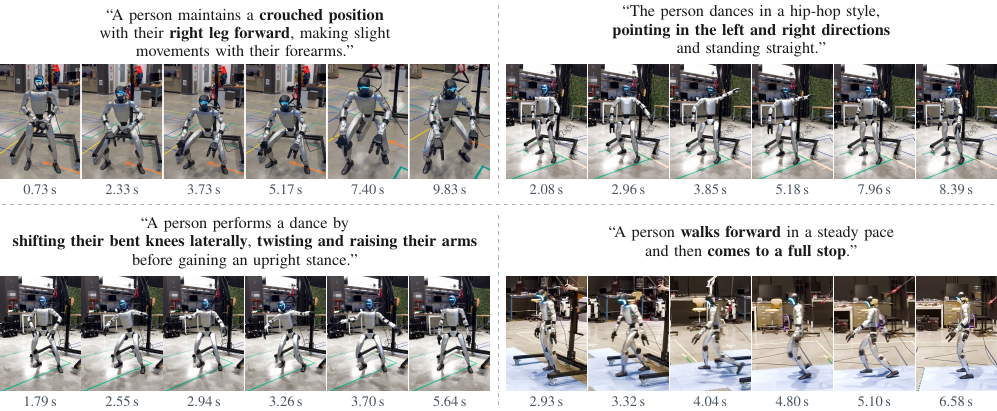}
    \caption{\textbf{Zero-shot real-robot deployment on Unitree G1.} Each panel shows six timestamped frames from a real-world rollout executed zero-shot by one-step \ours{} + Motion RDM at 50~Hz on a physical Unitree G1 humanoid, without real-world fine-tuning, motion capture, or a separate tracking controller. Across diverse motion types, \ours{} executes each text prompt smoothly while maintaining physical balance.}
    \label{fig:real-humanoid-deployment}
\end{figure}

Finally, \Cref{fig:real-humanoid-deployment} shows four zero-shot real-world rollouts executed by one-step \ours{} + Motion RDM on a physical Unitree G1 humanoid without fine-tuning, motion capture, or a separate tracker.
Running at 50~Hz onboard, \ours{} generalizes cleanly across different motion types, executing diverse text-conditioned behaviors smoothly and stably.
Together with our simulation results, these rollouts confirm that motion- and representation-space training yields a real-time, text-faithful humanoid controller on physical hardware.

%% file: sections/5_conclusion.tex
\section{Conclusion}
\label{sec:conclusion}

We presented \ours{}, which eliminates a separate tracking policy by training a direct humanoid controller in motion space as a motion diffusion model.
Its composite motion denoiser combines a denoising Transformer, a closed-loop proprioceptive action head, and a SuperMimic-style differentiable world model, so \ours{} learns closed-loop actions implicitly without tracking teachers or action demonstrations and unifies text-driven control and zero-shot motion tracking within the same weights.
Operating in motion space further unlocks training and teacher-free Motion RDM post-training directly in a pretrained motion representation space, accelerating convergence ($3\times$ in FID; over $5\times$ in text alignment) and enabling direct one-step generation from text with the world model and CFG removed at deployment.

Trained on a single GPU, one-step \ours{} replaces costly two-stage stacks and teacher imitation with a single pipeline.
On BONES-SEED with Unitree G1, it substantially outperforms action-space UniPhys$^*$ and surpasses two-stage KIMODO + SONIC (and KIMODO + SuperMimic) across train-only and held-out TMR evaluators and a blinded human preference study (51\% text--motion alignment; 50\% motion quality), while the base denoiser at zero noise achieves 99.3\% zero-shot tracking success with lower local pose error than SONIC.
The same pipeline transfers seamlessly to the physics-based SOMA character and deploys zero-shot at 50~Hz on a real Unitree G1.

\noindent\textbf{Limitations and future work.}
Because \ours{} relies solely on proprioceptive observations for mocap-free deployment, it accumulates open-loop global root drift over long horizons; integrating lightweight egocentric vision or odometry could anchor global trajectories.
Moreover, our current experiments focus on flat-ground execution without scene geometry or objects.
Extending our motion-space diffusion and one-step RDM framework to rough terrain, long-horizon interactive control, and contact-rich scene or object interaction remains promising future work.

%% file: paper.bib
@misc{tevet2023mdm,
      title={Human Motion Diffusion Model}, 
      author={Guy Tevet and Sigal Raab and Brian Gordon and Yonatan Shafir and Daniel Cohen-Or and Amit H. Bermano},
      year={2022},
      eprint={2209.14916},
      archivePrefix={arXiv},
      primaryClass={cs.CV},
      url={https://arxiv.org/abs/2209.14916}, 
}

@misc{zhang2022motiondiffuse,
      title={{MotionDiffuse}: Text-Driven Human Motion Generation with Diffusion Model}, 
      author={Mingyuan Zhang and Zhongang Cai and Liang Pan and Fangzhou Hong and Xinying Guo and Lei Yang and Ziwei Liu},
      year={2022},
      eprint={2208.15001},
      archivePrefix={arXiv},
      primaryClass={cs.CV},
      url={https://arxiv.org/abs/2208.15001}, 
}

@misc{chen2023mld,
      title={Executing your Commands via Motion Diffusion in Latent Space}, 
      author={Xin Chen and Biao Jiang and Wen Liu and Zilong Huang and Bin Fu and Tao Chen and Jingyi Yu and Gang Yu},
      year={2023},
      eprint={2212.04048},
      archivePrefix={arXiv},
      primaryClass={cs.CV},
      url={https://arxiv.org/abs/2212.04048}, 
}

@misc{zhang2023t2mgpt,
      title={{T2M-GPT}: Generating Human Motion from Textual Descriptions with Discrete Representations}, 
      author={Jianrong Zhang and Yangsong Zhang and Xiaodong Cun and Shaoli Huang and Yong Zhang and Hongwei Zhao and Hongtao Lu and Xi Shen},
      year={2023},
      eprint={2301.06052},
      archivePrefix={arXiv},
      primaryClass={cs.CV},
      url={https://arxiv.org/abs/2301.06052}, 
}

@misc{jiang2023motiongpt,
      title={{MotionGPT}: Human Motion as a Foreign Language}, 
      author={Biao Jiang and Xin Chen and Wen Liu and Jingyi Yu and Gang Yu and Tao Chen},
      year={2023},
      eprint={2306.14795},
      archivePrefix={arXiv},
      primaryClass={cs.CV},
      url={https://arxiv.org/abs/2306.14795}, 
}

@misc{guo2024momask,
      title={{MoMask}: Generative Masked Modeling of {3D} Human Motions}, 
      author={Chuan Guo and Yuxuan Mu and Muhammad Gohar Javed and Sen Wang and Li Cheng},
      year={2023},
      eprint={2312.00063},
      archivePrefix={arXiv},
      primaryClass={cs.CV},
      url={https://arxiv.org/abs/2312.00063}, 
}

@misc{pinyoanuntapong2024mmm,
      title={{MMM}: Generative Masked Motion Model}, 
      author={Ekkasit Pinyoanuntapong and Pu Wang and Minwoo Lee and Chen Chen},
      year={2024},
      eprint={2312.03596},
      archivePrefix={arXiv},
      primaryClass={cs.CV},
      url={https://arxiv.org/abs/2312.03596}, 
}

@misc{meng2025mardm,
      title={Rethinking Diffusion for Text-Driven Human Motion Generation: Redundant Representations, Evaluation, and Masked Autoregression}, 
      author={Zichong Meng and Yiming Xie and Xiaogang Peng and Zeyu Han and Huaizu Jiang},
      year={2025},
      eprint={2411.16575},
      archivePrefix={arXiv},
      primaryClass={cs.CV},
      url={https://arxiv.org/abs/2411.16575}, 
}

@misc{meng2025acmdm,
      title={Absolute Coordinates Make Motion Generation Easy}, 
      author={Zichong Meng and Zeyu Han and Xiaogang Peng and Yiming Xie and Huaizu Jiang},
      year={2025},
      eprint={2505.19377},
      archivePrefix={arXiv},
      primaryClass={cs.CV},
      url={https://arxiv.org/abs/2505.19377}, 
}

@misc{rempe2026kimodo,
      title={{Kimodo}: Scaling Controllable Human Motion Generation}, 
      author={Davis Rempe and Mathis Petrovich and Ye Yuan and Haotian Zhang and Xue Bin Peng and Yifeng Jiang and Tingwu Wang and Umar Iqbal and David Minor and Michael de Ruyter and Jiefeng Li and Chen Tessler and Edy Lim and Eugene Jeong and Sam Wu and Ehsan Hassani and Michael Huang and Jin-Bey Yu and Chaeyeon Chung and Lina Song and Olivier Dionne and Jan Kautz and Simon Yuen and Sanja Fidler},
      year={2026},
      eprint={2603.15546},
      archivePrefix={arXiv},
      primaryClass={cs.CV},
      url={https://arxiv.org/abs/2603.15546}, 
}

@misc{zhao2026ardy,
      title={{ARDY}: Autoregressive Diffusion with Hybrid Representation for Interactive Human Motion Generation}, 
      author={Kaifeng Zhao and Mathis Petrovich and Haotian Zhang and Tingwu Wang and Siyu Tang and Davis Rempe},
      year={2026},
      eprint={2607.08741},
      archivePrefix={arXiv},
      primaryClass={cs.GR},
      doi={https://doi.org/10.1145/3811284},
      url={https://arxiv.org/abs/2607.08741}, 
}

@misc{tevet2025closd,
      title={{CLoSD}: Closing the Loop between Simulation and Diffusion for multi-task character control}, 
      author={Guy Tevet and Sigal Raab and Setareh Cohan and Daniele Reda and Zhengyi Luo and Xue Bin Peng and Amit H. Bermano and Michiel van de Panne},
      year={2024},
      eprint={2410.03441},
      archivePrefix={arXiv},
      primaryClass={cs.CV},
      url={https://arxiv.org/abs/2410.03441}, 
}

@misc{luo2025sonic,
      title={{SONIC}: Supersizing Motion Tracking for Natural Humanoid Whole-Body Control}, 
      author={Zhengyi Luo and Ye Yuan and Tingwu Wang and Chenran Li and Fernando Castañeda and Sirui Chen and Zi-Ang Cao and Jiefeng Li and David Minor and Qingwei Ben and Jinhyung Park and David Sami and Zi Wang and Xingye Da and Runyu Ding and Cyrus Hogg and Lina Song and Edy Lim and Eugene Jeong and Tairan He and Haoru Xue and Wenli Xiao and Simon Yuen and Jan Kautz and Yan Chang and Umar Iqbal and Linxi ``Jim'' Fan and Yuke Zhu},
      year={2026},
      eprint={2511.07820},
      archivePrefix={arXiv},
      primaryClass={cs.RO},
      doi={https://doi.org/10.1126/scirobotics.aed4592},
      url={https://arxiv.org/abs/2511.07820}, 
}

@misc{truong2024pdp,
      title={{PDP}: Physics-Based Character Animation via Diffusion Policy}, 
      author={Takara E. Truong and Michael Piseno and Zhaoming Xie and C. Karen Liu},
      year={2024},
      eprint={2406.00960},
      archivePrefix={arXiv},
      primaryClass={cs.GR},
      doi={https://doi.org/10.1145/3680528.3687683},
      url={https://arxiv.org/abs/2406.00960}, 
}

@misc{wu2025uniphys,
      title={{UniPhys}: Unified Planner and Controller with Diffusion for Flexible Physics-Based Character Control}, 
      author={Yan Wu and Korrawe Karunratanakul and Zhengyi Luo and Siyu Tang},
      year={2025},
      eprint={2504.12540},
      archivePrefix={arXiv},
      primaryClass={cs.GR},
      url={https://arxiv.org/abs/2504.12540}, 
}

@misc{li2026mind,
      title={{MIND}: Multi-Scale Intent Diffusion for Text-Driven Physics-Based Humanoid Control}, 
      author={Bin Li and Ruichi Zhang and Han Liang and Jingyan Zhang and Juze Zhang and Xin Chen and Jingya Wang},
      year={2026},
      eprint={2605.26006},
      archivePrefix={arXiv},
      primaryClass={cs.CV},
      url={https://arxiv.org/abs/2605.26006}, 
}

@misc{zhang2026script,
      title={{SCRIPT}: Scalable Diffusion Policy with Multi-stage Training for Language-driven Physics-Based Humanoid Control}, 
      author={Jingyan Zhang and Han Liang and Ruichi Zhang and Bin Li and Juze Zhang and Xin Chen and Jingya Wang and Lan Xu and Jingyi Yu},
      year={2026},
      eprint={2605.22894},
      archivePrefix={arXiv},
      primaryClass={cs.GR},
      url={https://arxiv.org/abs/2605.22894}, 
}

@inproceedings{supermimic2026,
      title={{SuperMimic}: Scaling Humanoid Whole-Body Control with One Differentiable World Model}, 
      author={Qiayuan Liao and Yiyang Shao and Junfeng Long and Kevin Zakka and Roberto Horowitz and Pieter Abbeel and Koushil Sreenath},
      year={2026},
      booktitle={CoRL}
}

@misc{ren2023insactor,
      title={{InsActor}: Instruction-driven Physics-based Characters}, 
      author={Jiawei Ren and Mingyuan Zhang and Cunjun Yu and Xiao Ma and Liang Pan and Ziwei Liu},
      year={2023},
      eprint={2312.17135},
      archivePrefix={arXiv},
      primaryClass={cs.CV},
      url={https://arxiv.org/abs/2312.17135}, 
}

@misc{yao2024moconvq,
      title={{MoConVQ}: Unified Physics-Based Motion Control via Scalable Discrete Representations}, 
      author={Heyuan Yao and Zhenhua Song and Yuyang Zhou and Tenglong Ao and Baoquan Chen and Libin Liu},
      year={2023},
      eprint={2310.10198},
      archivePrefix={arXiv},
      primaryClass={cs.CV},
      url={https://arxiv.org/abs/2310.10198}, 
}

@misc{feng2026rdm,
      title={Representation Distribution Matching for One-Step Visual Generation}, 
      author={Lan Feng and Wuyang Li and Eloi Zablocki and Matthieu Cord and Alexandre Alahi},
      year={2026},
      eprint={2607.02375},
      archivePrefix={arXiv},
      primaryClass={cs.CV},
      url={https://arxiv.org/abs/2607.02375}, 
}

@misc{yang2026fdloss,
      title={Representation {Fr\'echet} Loss for Visual Generation}, 
      author={Jiawei Yang and Zhengyang Geng and Xuan Ju and Yonglong Tian and Yue Wang},
      year={2026},
      eprint={2604.28190},
      archivePrefix={arXiv},
      primaryClass={cs.CV},
      url={https://arxiv.org/abs/2604.28190}, 
}

@misc{meng2026virdm,
      title={{ViRDM}: Taming Representation Distribution Matching for Few-Step Causal Video Generation}, 
      author={Zichong Meng and Chongjian Ge and Chun-Hao P. Huang and Yang Zhou and Huaizu Jiang},
      year={2026},
      eprint={2609.28923},
      archivePrefix={arXiv},
      primaryClass={cs.CV},
      url={https://arxiv.org/abs/2609.28923}, 
}

@misc{petrovich2023tmr,
      title={{TMR}: Text-to-Motion Retrieval Using Contrastive {3D} Human Motion Synthesis}, 
      author={Mathis Petrovich and Michael J. Black and Gül Varol},
      year={2023},
      eprint={2305.00976},
      archivePrefix={arXiv},
      primaryClass={cs.CV},
      url={https://arxiv.org/abs/2305.00976}, 
}

@inproceedings{zhou2019continuity,
  title={On the Continuity of Rotation Representations in Neural Networks},
  author={Zhou, Yi and Barnes, Connelly and Lu, Jingwan and Yang, Jimei and Li, Hao},
  booktitle={Proceedings of the IEEE/CVF Conference on Computer Vision and Pattern Recognition},
  year={2019},
  url={https://arxiv.org/abs/1812.07035}
}

@misc{behnamghader2024llm2vec,
  title={{LLM2Vec}: Large Language Models Are Secretly Powerful Text Encoders},
  author={BehnamGhader, Parishad and Adlakha, Vaibhav and Mosbach, Marius and Bahdanau, Dzmitry and Chapados, Nicolas and Reddy, Siva},
  year={2024},
  eprint={2404.05961},
  archivePrefix={arXiv},
  primaryClass={cs.CL},
  url={https://arxiv.org/abs/2404.05961}
}

@misc{liao2025beyondmimic,
  title={{BeyondMimic}: From Motion Tracking to Versatile Humanoid Control via Guided Diffusion},
  author={Liao, Qiayuan and Truong, Takara E. and Huang, Xiaoyu and Gao, Yuman and Tevet, Guy and Sreenath, Koushil and Liu, C. Karen},
  year={2025},
  eprint={2508.08241},
  archivePrefix={arXiv},
  primaryClass={cs.RO},
  url={https://arxiv.org/abs/2508.08241}
}

@misc{ho2022classifierfree,
  title={Classifier-Free Diffusion Guidance},
  author={Ho, Jonathan and Salimans, Tim},
  year={2022},
  eprint={2207.12598},
  archivePrefix={arXiv},
  primaryClass={cs.LG},
  url={https://arxiv.org/abs/2207.12598}
}

@misc{oord2018cpc,
  title={Representation Learning with Contrastive Predictive Coding},
  author={van den Oord, Aaron and Li, Yazhe and Vinyals, Oriol},
  year={2018},
  eprint={1807.03748},
  archivePrefix={arXiv},
  primaryClass={cs.LG},
  url={https://arxiv.org/abs/1807.03748}
}

@inproceedings{johnson2016perceptual,
  title={Perceptual Losses for Real-Time Style Transfer and Super-Resolution},
  author={Johnson, Justin and Alahi, Alexandre and Fei-Fei, Li},
  booktitle={European Conference on Computer Vision},
  year={2016},
  url={https://arxiv.org/abs/1603.08155}
}

@misc{lucas2018perceptual,
  title={Generative Adversarial Networks and Perceptual Losses for Video Super-Resolution},
  author={Lucas, Alice and Lopez Tapia, Santiago and Molina, Rafael and Katsaggelos, Aggelos K.},
  year={2018},
  eprint={1806.05764},
  archivePrefix={arXiv},
  primaryClass={cs.CV},
  url={https://arxiv.org/abs/1806.05764}
}

@inproceedings{yu2025repa,
  title={Representation Alignment for Generation: Training Diffusion Transformers Is Easier Than You Think},
  author={Yu, Sihyun and Kwak, Sangkyung and Jang, Huiwon and Jeong, Jongheon and Huang, Jonathan and Shin, Jinwoo and Xie, Saining},
  booktitle={International Conference on Learning Representations},
  year={2025},
  url={https://arxiv.org/abs/2410.06940}
}

@misc{bones2026seed,
  title={{BONES-SEED}: Skeletal Everyday Embodiment Dataset},
  author={{Bones Studio}},
  year={2026},
  url={https://huggingface.co/datasets/bones-studio/seed}
}

@InProceedings{humanml3d,
    author    = {Guo, Chuan and Zou, Shihao and Zuo, Xinxin and Wang, Sen and Ji, Wei and Li, Xingyu and Cheng, Li},
    title     = {Generating Diverse and Natural {3D} Human Motions From Text},
    booktitle = {Proceedings of the IEEE/CVF Conference on Computer Vision and Pattern Recognition (CVPR)},
    month     = {June},
    year      = {2022},
    pages     = {5152-5161}
}

@inproceedings{chi2023diffusionpolicy,
  title={Diffusion Policy: Visuomotor Policy Learning via Action Diffusion},
  author={Chi, Cheng and Xu, Zhenjia and Feng, Siyuan and Cousineau, Eric and Du, Yilun and Burchfiel, Benjamin and Tedrake, Russ and Song, Shuran},
  booktitle={Robotics: Science and Systems (RSS)},
  year={2023}
}

@inproceedings{luo2023phc,
  title={Perpetual Humanoid Control for Real-time Simulated Avatars},
  author={Luo, Zhengyi and Cao, Jinkun and Winkler, Alexander and Kitani, Kris and Xu, Weipeng},
  booktitle={Proceedings of the IEEE/CVF International Conference on Computer Vision (ICCV)},
  year={2023}
}

@inproceedings{luo2024pulse,
  title={Universal Humanoid Motion Representations for Physics-Based Control},
  author={Luo, Zhengyi and Cao, Jinkun and Merel, Josh and Winkler, Alexander and Huang, Jing and Kitani, Kris M. and Xu, Weipeng},
  booktitle={International Conference on Learning Representations (ICLR)},
  year={2024}
}

@article{tessler2024maskedmimic,
  title={{MaskedMimic}: Unified Physics-Based Character Control Through Masked Motion Inpainting},
  author={Tessler, Chen and Guo, Yunrong and Nabati, Ofir and Chechik, Gal and Peng, Xue Bin},
  journal={ACM Transactions on Graphics (TOG)},
  year={2024}
}

@misc{huang2025diffusecloc,
  title={{Diffuse-CLoC}: Guided Diffusion for Physics-based Character Look-ahead Control},
  author={Huang, Xiaoyu and Truong, Takara and Zhang, Yunbo and Yu, Fangzhou and Sleiman, Jean Pierre and Hodgins, Jessica and Sreenath, Koushil and Farshidian, Farbod},
  year={2025},
  eprint={2503.11801},
  archivePrefix={arXiv},
  primaryClass={cs.GR},
  url={https://arxiv.org/abs/2503.11801}
}

@misc{xie2026textop,
  title={{TextOp}: Real-time Interactive Text-Driven Humanoid Robot Motion Generation and Control},
  author={Xie, Weiji and Zheng, Jiakun and Han, Jinrui and Shi, Jiyuan and Zhang, Weinan and Bai, Chenjia and Li, Xuelong},
  year={2026},
  eprint={2602.07439},
  archivePrefix={arXiv},
  primaryClass={cs.RO},
  url={https://arxiv.org/abs/2602.07439}
}

@misc{wu2026adapt,
  title={{ADAPT}: Agile Diffusion Action Priors for Robust and Steerable Online Text-Driven Humanoid Control},
  author={Wu, Yan and Li, Chenhao and Zhao, Kaifeng and Li, Gen and Hutter, Marco and Tang, Siyu},
  year={2026},
  eprint={2609.00677},
  archivePrefix={arXiv},
  primaryClass={cs.RO},
  url={https://arxiv.org/abs/2609.00677}
}

@misc{ye2026predactor,
  title={{PredActor}: Predictive Action Diffusion for Steerable Onboard Humanoid Control},
  author={Ye, Lei and Gao, Haibo and Li, Yitang and Xu, Peng and Jing, Zetong and Sun, Junhan and Dong, Fanrong and Han, Ziqi and Wang, Xue and Sun, Jianhua and Lu, Cewu and Zhao, Hao and Ding, Liang},
  year={2026},
  eprint={2609.24840},
  archivePrefix={arXiv},
  primaryClass={cs.RO},
  url={https://arxiv.org/abs/2609.24840}
}

@misc{huang2026onesteer,
  title={{OneSteer: Unlocking Steerable General Humanoid Motion Tracking via One-Step Diffusion Whole-Body Control}},
  author={Yifei Huang and Yazhao Yang and Li Weijia and Tianle Shi and Ji Jin and Zhihui Cai and Zihao Liu and Jianzhuang Zhao and Songlin Dong and Xinyuan Chang and Yihong Gong and Dian Shen and Zhiheng Ma},
  year={2026},
  eprint={2610.41354},
  archivePrefix={arXiv},
  primaryClass={cs.RO},
  url={https://arxiv.org/abs/2610.41354}
}

@misc{kang2026semphys,
  title={{SemPhys}: Semantic-Physical Co-Learning for Humanoid Motion Generation via Differentiable World Models},
  author={Kang, Zejian and Wang, Yeqiang and Chen, Zekai and Shen, Boyang and Ma, Mingyu and Wu, Bingqian and Zhou, Fan and Zhang, Jianjie and Shen, Chentao and Yang, Wentao and Qian, Rui and Huang, Xiangru},
  year={2026},
  eprint={2611.24074},
  archivePrefix={arXiv},
  primaryClass={cs.RO},
  url={https://arxiv.org/abs/2611.24074}
}

@misc{wu2026diffgroot,
  title={{DiffGR00T}: Execution-Aware Differentiable Training for Humanoid Whole-Body Vision-Language-Action Models},
  author={Wu, Sichen and Sun, Qian and Liu, Mengfan and Qin, Weikai and Zhu, Bike and Wang, Hesheng},
  year={2026},
  eprint={2611.32665},
  archivePrefix={arXiv},
  primaryClass={cs.RO},
  url={https://arxiv.org/abs/2611.32665}
}

@misc{xing2026dynamimic,
  title={{DynaMimic}: A Physics-Informed World Model for Humanoid Motion Tracking},
  author={Xing, Chaoyue and Huang, Linyi and He, Yiting and Yin, Yixuan and Hou, Siqi and Zhang, Yi and Pan, Liyuan and Liu, Miaomiao and Liu, Daqi},
  year={2026},
  eprint={2611.32944},
  archivePrefix={arXiv},
  primaryClass={cs.RO},
  url={https://arxiv.org/abs/2611.32944}
}

@misc{dong2026robomo,
  title={{RoboMo}: Bridging Humanoid Motion Generation and Whole-Body Dynamics via a Motion-Tracker-Guided Differentiable World Model},
  author={Dong, Chenhui and Wang, Zhipeng and Xu, Haozhe and Feng, Wenhao and Zhao, Yifei and Zhou, Yanmin and He, Bin},
  year={2026},
  eprint={2612.06159},
  archivePrefix={arXiv},
  primaryClass={cs.RO},
  url={https://arxiv.org/abs/2612.06159}
}

@misc{deng2026drifting,
  title={{Generative Modeling via Drifting}},
  author={Mingyang Deng and He Li and Tianhong Li and Yilun Du and Kaiming He},
  year={2026},
  eprint={2602.04770},
  archivePrefix={arXiv},
  primaryClass={cs.LG},
  url={https://arxiv.org/abs/2602.04770}
}

@misc{peng2018deepmimic,
  title={{DeepMimic: Example-Guided Deep Reinforcement Learning of Physics-Based Character Skills}},
  author={Xue Bin Peng and Pieter Abbeel and Sergey Levine and Michiel van de Panne},
  year={2018},
  eprint={1804.02717},
  archivePrefix={arXiv},
  primaryClass={cs.GR},
  url={https://arxiv.org/abs/1804.02717}
}

@misc{peng2021amp,
  title={{AMP: Adversarial Motion Priors for Stylized Physics-Based Character Control}},
  author={Xue Bin Peng and Ze Ma and Pieter Abbeel and Sergey Levine and Angjoo Kanazawa},
  year={2021},
  eprint={2104.02180},
  archivePrefix={arXiv},
  primaryClass={cs.GR},
  url={https://arxiv.org/abs/2104.02180}
}

@misc{peng2022ase,
  title={{ASE: Large-Scale Reusable Adversarial Skill Embeddings for Physically Simulated Characters}},
  author={Xue Bin Peng and Yunrong Guo and Lina Halper and Sergey Levine and Sanja Fidler},
  year={2022},
  eprint={2205.01906},
  archivePrefix={arXiv},
  primaryClass={cs.GR},
  url={https://arxiv.org/abs/2205.01906}
}

@misc{tessler2023calm,
  title={{CALM: Conditional Adversarial Latent Models for Directable Virtual Characters}},
  author={Chen Tessler and Yoni Kasten and Yunrong Guo and Shie Mannor and Gal Chechik and Xue Bin Peng},
  year={2023},
  eprint={2305.02195},
  archivePrefix={arXiv},
  primaryClass={cs.CV},
  url={https://arxiv.org/abs/2305.02195}
}

@misc{yao2022controlvae,
  title={{ControlVAE: Model-Based Learning of Generative Controllers for Physics-Based Characters}},
  author={Heyuan Yao and Zhenhua Song and Baoquan Chen and Libin Liu},
  year={2022},
  eprint={2210.06063},
  archivePrefix={arXiv},
  primaryClass={cs.GR},
  url={https://arxiv.org/abs/2210.06063}
}

@misc{ren2023diffmimic,
  title={{DiffMimic: Efficient Motion Mimicking with Differentiable Physics}},
  author={Jiawei Ren and Cunjun Yu and Siwei Chen and Xiao Ma and Liang Pan and Ziwei Liu},
  year={2023},
  eprint={2304.03274},
  archivePrefix={arXiv},
  primaryClass={cs.CV},
  url={https://arxiv.org/abs/2304.03274}
}

@misc{juravsky2023padl,
  title={{PADL: Language-Directed Physics-Based Character Control}},
  author={Jordan Juravsky and Yunrong Guo and Sanja Fidler and Xue Bin Peng},
  year={2023},
  eprint={2301.13868},
  archivePrefix={arXiv},
  primaryClass={cs.LG},
  url={https://arxiv.org/abs/2301.13868}
}

@misc{juravsky2024superpadl,
  title={{SuperPADL: Scaling Language-Directed Physics-Based Control with Progressive Supervised Distillation}},
  author={Jordan Juravsky and Yunrong Guo and Sanja Fidler and Xue Bin Peng},
  year={2024},
  eprint={2407.10481},
  archivePrefix={arXiv},
  primaryClass={cs.LG},
  url={https://arxiv.org/abs/2407.10481}
}

@misc{yuan2023physdiff,
  title={{PhysDiff: Physics-Guided Human Motion Diffusion Model}},
  author={Ye Yuan and Jiaming Song and Umar Iqbal and Arash Vahdat and Jan Kautz},
  year={2022},
  eprint={2212.02500},
  archivePrefix={arXiv},
  primaryClass={cs.CV},
  url={https://arxiv.org/abs/2212.02500}
}

@inproceedings{serifi2024robotmdm,
  title={{Robot Motion Diffusion Model: Motion Generation for Robotic Characters}},
  author={Agon Serifi and Ruben Grandia and Espen Knoop and Markus Gross and Moritz B{\"a}cher},
  booktitle={SIGGRAPH Asia 2024 Conference Papers},
  year={2024}
}

@misc{he2024omnih2o,
  title={{OmniH2O: Universal and Dexterous Human-to-Humanoid Whole-Body Teleoperation and Learning}},
  author={Tairan He and Zhengyi Luo and Xialin He and Wenli Xiao and Chong Zhang and Weinan Zhang and Kris Kitani and Changliu Liu and Guanya Shi},
  year={2024},
  eprint={2406.08858},
  archivePrefix={arXiv},
  primaryClass={cs.RO},
  url={https://arxiv.org/abs/2406.08858}
}

@misc{ji2024exbody2,
  title={{ExBody2: Advanced Expressive Humanoid Whole-Body Control}},
  author={Mazeyu Ji and Xuanbin Peng and Fangchen Liu and Jialong Li and Ge Yang and Xuxin Cheng and Xiaolong Wang},
  year={2024},
  eprint={2412.13196},
  archivePrefix={arXiv},
  primaryClass={cs.RO},
  url={https://arxiv.org/abs/2412.13196}
}

@misc{he2024hover,
  title={{HOVER: Versatile Neural Whole-Body Controller for Humanoid Robots}},
  author={Tairan He and Wenli Xiao and Toru Lin and Zhengyi Luo and Zhenjia Xu and Zhenyu Jiang and Jan Kautz and Changliu Liu and Guanya Shi and Xiaolong Wang and Linxi Fan and Yuke Zhu},
  year={2024},
  eprint={2410.21229},
  archivePrefix={arXiv},
  primaryClass={cs.RO},
  url={https://arxiv.org/abs/2410.21229}
}

@misc{he2025asap,
  title={{ASAP: Aligning Simulation and Real-World Physics for Learning Agile Humanoid Whole-Body Skills}},
  author={Tairan He and Jiawei Gao and Wenli Xiao and Yuanhang Zhang and Zi Wang and Jiashun Wang and Zhengyi Luo and Guanqi He and Nikhil Sobanbab and Chaoyi Pan and Zeji Yi and Guannan Qu and Kris Kitani and Jessica Hodgins and Linxi ``Jim'' Fan and Yuke Zhu and Changliu Liu and Guanya Shi},
  year={2025},
  eprint={2502.01143},
  archivePrefix={arXiv},
  primaryClass={cs.RO},
  url={https://arxiv.org/abs/2502.01143}
}

@misc{chen2025gmt,
  title={{GMT: General Motion Tracking for Humanoid Whole-Body Control}},
  author={Zixuan Chen and Mazeyu Ji and Xuxin Cheng and Xuanbin Peng and Xue Bin Peng and Xiaolong Wang},
  year={2025},
  eprint={2506.14770},
  archivePrefix={arXiv},
  primaryClass={cs.RO},
  url={https://arxiv.org/abs/2506.14770}
}

@misc{zhang2025any2track,
  title={{Track Any Motions under Any Disturbances}},
  author={Zhikai Zhang and Jun Guo and Chao Chen and Jilong Wang and Chenghuai Lin and Yunrui Lian and Han Xue and Zhenrong Wang and Maoqi Liu and Jiangran Lyu and Huaping Liu and He Wang and Li Yi},
  year={2025},
  eprint={2509.13833},
  archivePrefix={arXiv},
  primaryClass={cs.RO},
  url={https://arxiv.org/abs/2509.13833}
}

@misc{li2025bfmzero,
  title={{BFM-Zero: A Promptable Behavioral Foundation Model for Humanoid Control Using Unsupervised Reinforcement Learning}},
  author={Yitang Li and Zhengyi Luo and Tonghe Zhang and Cunxi Dai and Anssi Kanervisto and Andrea Tirinzoni and Haoyang Weng and Kris Kitani and Mateusz Guzek and Ahmed Touati and Alessandro Lazaric and Matteo Pirotta and Guanya Shi},
  year={2025},
  eprint={2511.04131},
  archivePrefix={arXiv},
  primaryClass={cs.RO},
  url={https://arxiv.org/abs/2511.04131}
}

@misc{chen2026holomotion,
  title={{HoloMotion-1 Technical Report}},
  author={Maiyue Chen and Kaihui Wang and Bo Zhang and Xihan Ma and Zhiyuan Yang and Yi Ren and Qijun Huang and Zihao Zhu and Yucheng Wang and Zhizhong Su},
  year={2026},
  eprint={2605.15336},
  archivePrefix={arXiv},
  primaryClass={cs.RO},
  url={https://arxiv.org/abs/2605.15336}
}

@misc{shao2025langwbc,
  title={{LangWBC: Language-directed Humanoid Whole-Body Control via End-to-end Learning}},
  author={Yiyang Shao and Xiaoyu Huang and Bike Zhang and Qiayuan Liao and Yuman Gao and Yufeng Chi and Zhongyu Li and Sophia Shao and Koushil Sreenath},
  year={2025},
  eprint={2504.21738},
  archivePrefix={arXiv},
  primaryClass={cs.RO},
  url={https://arxiv.org/abs/2504.21738}
}

@misc{li2025roboghost,
  title={{From Language to Locomotion: Retargeting-free Humanoid Control via Motion Latent Guidance}},
  author={Zhe Li and Cheng Chi and Yangyang Wei and Boan Zhu and Yibo Peng and Tao Huang and Pengwei Wang and Zhongyuan Wang and Shanghang Zhang and Chang Xu},
  year={2025},
  eprint={2510.14952},
  archivePrefix={arXiv},
  primaryClass={cs.RO},
  url={https://arxiv.org/abs/2510.14952}
}

@misc{huang2024diffuseloco,
  title={{DiffuseLoco: Real-Time Legged Locomotion Control with Diffusion from Offline Datasets}},
  author={Xiaoyu Huang and Yufeng Chi and Ruofeng Wang and Zhongyu Li and Xue Bin Peng and Sophia Shao and Borivoje Nikolic and Koushil Sreenath},
  year={2024},
  eprint={2404.19264},
  archivePrefix={arXiv},
  primaryClass={cs.RO},
  url={https://arxiv.org/abs/2404.19264}
}

@misc{wang2025sentinel,
  title={{SENTINEL: A Fully End-to-End Language-Action Model for Humanoid Whole Body Control}},
  author={Yuxuan Wang and Haobin Jiang and Shiqing Yao and Ziluo Ding and Zongqing Lu},
  year={2025},
  eprint={2511.19236},
  archivePrefix={arXiv},
  primaryClass={cs.RO},
  url={https://arxiv.org/abs/2511.19236}
}

@misc{carroll2026scdp,
  title={{SCDP: Learning Humanoid Locomotion from Partial Observations via Mixed-Observation Distillation}},
  author={Milo Carroll and Tianhu Peng and Lingfan Bao and Chengxu Zhou and Zhibin Li},
  year={2026},
  eprint={2603.09574},
  archivePrefix={arXiv},
  primaryClass={cs.RO},
  url={https://arxiv.org/abs/2603.09574}
}

@misc{zhang2026physmodpo,
  title={{PhysMoDPO: Physically-Plausible Humanoid Motion with Preference Optimization}},
  author={Yangsong Zhang and Anujith Muraleedharan and Rikhat Akizhanov and Abdul Ahad Butt and G{\"u}l Varol and Pascal Fua and Fabio Pizzati and Ivan Laptev},
  year={2026},
  eprint={2603.13228},
  archivePrefix={arXiv},
  primaryClass={cs.LG},
  url={https://arxiv.org/abs/2603.13228}
}

@misc{jia2026echo,
  title={{ECHO: Edge-Cloud Humanoid Orchestration for Language-to-Motion Control}},
  author={Haozhe Jia and Jianfei Song and Yuan Zhang and Honglei Jin and Youcheng Fan and Wenshuo Chen and Wei Zhang and Yutao Yue},
  year={2026},
  eprint={2603.16188},
  archivePrefix={arXiv},
  primaryClass={cs.CV},
  url={https://arxiv.org/abs/2603.16188}
}

@misc{cho2026safeflow,
  title={{SafeFlow: Real-Time Text-Driven Humanoid Whole-Body Control via Physics-Guided Rectified Flow and Selective Safety Gating}},
  author={Hanbyel Cho and Sang-Hun Kim and Jeonguk Kang and Donghan Koo},
  year={2026},
  eprint={2603.23983},
  archivePrefix={arXiv},
  primaryClass={cs.RO},
  url={https://arxiv.org/abs/2603.23983}
}

@misc{huang2026omg,
  title={{OMG: Omni-Modal Motion Generation for Generalist Humanoid Control}},
  author={Siqiao Huang and Kun-Ying Lee and Dongming Qiao and Guanqi He and Zhenyu Wang and Yitang Li and Shaoting Zhu and Hang Zhao},
  year={2026},
  eprint={2606.10340},
  archivePrefix={arXiv},
  primaryClass={cs.RO},
  url={https://arxiv.org/abs/2606.10340}
}

@misc{cao2026texedo,
  title={{TEXEDO: Test Time Scaling for Controller-aware Language-conditioned Humanoid Motion Generation}},
  author={Jianuo Cao and Yuxin Chen and Yuzhen Song and Masayoshi Tomizuka and Chenran Li and Thomas Tian},
  year={2026},
  eprint={2606.22998},
  archivePrefix={arXiv},
  primaryClass={cs.RO},
  url={https://arxiv.org/abs/2606.22998}
}

@misc{chen2026reactivebfm,
  title={{ReactiveBFM: Reactive Closed-Loop Motion Planning Towards Universal Humanoid Whole-Body Control}},
  author={Xiao Chen and Weishuai Zeng and Xiaojie Niu and Zirui Wang and Jianan Li and Huayi Wang and Furui Xu and Jiahe Chen and Weixiang Zhong and Lihe Ding and Kailin Li and Jiangmiao Pang and Tai Wang and Tianfan Xue and Jingbo Wang},
  year={2026},
  eprint={2606.30362},
  archivePrefix={arXiv},
  primaryClass={cs.RO},
  url={https://arxiv.org/abs/2606.30362}
}

@misc{lu2026nablamimic,
  title={{$\nabla$Mimic: Ultra-Efficient Humanoid Control with Differentiable Simulation}},
  author={Weyl Lu and Yubei Chen},
  year={2026},
  eprint={2610.41654},
  archivePrefix={arXiv},
  primaryClass={cs.RO},
  url={https://arxiv.org/abs/2610.41654}
}

@misc{han2026lyric,
  title={{LYRIC: Language-Driven Physics-Based Character Control for Contact-Rich Whole-Body Object Interaction}},
  author={Zeyu Han and Zichong Meng and Julian Tanke and Minami Matsumoto and Sergey Bashkirov and Yingruo Fan and Selim Engin and Dongseok Shim and Takashi Shibuya and Yuki Mitsufuji and Huaizu Jiang},
  year={2026},
  eprint={2609.19688},
  archivePrefix={arXiv},
  primaryClass={cs.RO},
  url={https://arxiv.org/abs/2609.19688}
}

@misc{tevet2022motionclip,
  title={{MotionCLIP: Exposing Human Motion Generation to CLIP Space}},
  author={Guy Tevet and Brian Gordon and Amir Hertz and Amit H. Bermano and Daniel Cohen-Or},
  year={2022},
  eprint={2203.08063},
  archivePrefix={arXiv},
  primaryClass={cs.CV},
  url={https://arxiv.org/abs/2203.08063}
}

@misc{he2025molingo,
  title={{MoLingo: Motion-Language Alignment for Text-to-Human Motion Generation}},
  author={Yannan He and Garvita Tiwari and Xiaohan Zhang and Pankaj Bora and Tolga Birdal and Jan Eric Lenssen and Gerard Pons-Moll},
  year={2025},
  eprint={2512.13840},
  archivePrefix={arXiv},
  primaryClass={cs.CV},
  url={https://arxiv.org/abs/2512.13840}
}

@misc{weng2025realign,
  title={{ReAlign: Text-to-Motion Generation via Step-Aware Reward-Guided Alignment}},
  author={Wanjiang Weng and Xiaofeng Tan and Junbo Wang and Guo-Sen Xie and Pan Zhou and Hongsong Wang},
  year={2025},
  eprint={2511.19217},
  archivePrefix={arXiv},
  primaryClass={cs.CV},
  url={https://arxiv.org/abs/2511.19217}
}

@inproceedings{dosovitskiy2021vit,
  title={{An Image is Worth 16x16 Words: Transformers for Image Recognition at Scale}},
  author={Alexey Dosovitskiy and Lucas Beyer and Alexander Kolesnikov and Dirk Weissenborn and Xiaohua Zhai and Thomas Unterthiner and Mostafa Dehghani and Matthias Minderer and Georg Heigold and Sylvain Gelly and Jakob Uszkoreit and Neil Houlsby},
  booktitle={International Conference on Learning Representations (ICLR)},
  year={2021},
  url={https://arxiv.org/abs/2010.11929}
}

@inproceedings{lipman2023flow,
  title={{Flow Matching for Generative Modeling}},
  author={Yaron Lipman and Ricky T. Q. Chen and Heli Ben-Hamu and Maximilian Nickel and Matt Le},
  booktitle={International Conference on Learning Representations (ICLR)},
  year={2023},
  eprint={2210.02747},
  archivePrefix={arXiv},
  url={https://arxiv.org/abs/2210.02747}
}

@inproceedings{liu2023flow,
  title={{Flow Straight and Fast: Learning to Generate and Transfer Data with Rectified Flow}},
  author={Xingchao Liu and Chengyue Gong and Qiang Liu},
  booktitle={International Conference on Learning Representations (ICLR)},
  year={2023},
  eprint={2209.03003},
  archivePrefix={arXiv},
  url={https://arxiv.org/abs/2209.03003}
}

@inproceedings{kingma2015adam,
  title={{Adam: A Method for Stochastic Optimization}},
  author={Diederik P. Kingma and Jimmy Ba},
  booktitle={International Conference on Learning Representations (ICLR)},
  year={2015},
  eprint={1412.6980},
  archivePrefix={arXiv},
  url={https://arxiv.org/abs/1412.6980}
}
